\pdfoutput=1
\documentclass[5p,twocolumn,number,sort&compress]{elsarticle}


\usepackage{epsfig}
\usepackage{multirow}
\usepackage{dsfont}
\usepackage{graphicx}
\usepackage[usenames]{color}
\usepackage{algorithm}
\usepackage{algorithmicx}
\usepackage{algpseudocode}
\usepackage{gensymb}
\usepackage{caption}
\usepackage[utf8]{inputenc}
\usepackage{url}
\usepackage{amsmath}
\usepackage{amssymb}
\usepackage{booktabs}
\usepackage{tabularx}
\usepackage{siunitx}
\usepackage{makecell}
\usepackage{subcaption}
\usepackage{float}
\usepackage{tikz}
\usepackage{tikz-3dplot}
\usetikzlibrary{shapes.geometric, arrows.meta, positioning}

\usepackage{hyperref}
\hypersetup{hidelinks}
\definecolor{liquidblack}{rgb}{0.03,0.03,0.03}

\renewcommand{\vec}[1]{\mathbf{#1}}

\DeclareMathOperator{\clip}{clip} 

\usepackage{array}
\newcolumntype{L}[1]{>{\raggedright\let\newline\\\arraybackslash\hspace{0pt}}m{#1}}
\newcolumntype{C}[1]{>{\centering\let\newline\\\arraybackslash\hspace{0pt}}m{#1}}
\newcolumntype{R}[1]{>{\raggedleft\let\newline\\\arraybackslash\hspace{0pt}}m{#1}}

\usepackage{mathtools}

\newcommand{\wmblock}[1]{%
  \makebox[0.88\linewidth][l]{$\displaystyle
    \renewcommand{\arraystretch}{1.18}%
    \begin{array}{@{}l@{\hspace{0.45em}}r@{\;}l@{}}
      #1
    \end{array}$}%
}
\newcommand{\wmrow}[3]{\makebox[9.1em][l]{\textnormal{#1}} & \makebox[2.2em][r]{$\displaystyle #2$} & \displaystyle #3}

\usepackage{microtype}
\makeatletter
\def\ps@pprintTitle{%
  \let\@oddhead\@empty
  \let\@evenhead\@empty
  \let\@oddfoot\@empty
  \let\@evenfoot\@oddfoot
}
\makeatother
\begin{document}

\begin{frontmatter}

\title{Deep Reinforcement Learning for Planetary Exploration: Deploying IoT Networks During Descent to Titan}

\author[upct]{Francisco~J.~Parrado-Garc\'ia}
\ead{fco.parrado@upct.es}
\author[upct]{Javier~Vales-Alonso\corref{cor1}}
\ead{javier.vales@upct.es}
\cortext[cor1]{Corresponding author.}
\affiliation[upct]{organization={Department of Information and Communications Technologies, Universidad Polit\'ecnica de Cartagena},
  addressline={Plaza del Hospital 1}, city={Cartagena}, postcode={30202},
  country={Spain}}

\begin{abstract} 
Titan's dense atmosphere and methane-based hydrological cycle
make Saturn's largest moon a major exploration target, yet thick haze hides its
surface until the final kilometers of descent, preventing prior deployment
planning. Conventional missions are limited to single-site or sequential
exploration, missing the simultaneous wide-area in situ coverage needed to
study spatially distributed, time-varying processes. To address this, we
propose dropping an IoT mesh network of small sensor nodes and gateways from a
descending probe to monitor broad regions concurrently, including priority
sites like shorelines. This deployment requires coupled, sequential steering and release decisions in
real time. To compute them for an unpowered, gridfin-steered probe, we
investigate deep reinforcement learning (DRL) policies. These policies are
trained and evaluated in a procedural Titan simulator combining synthetic
terrains (hydrocarbon lakes, dry basins, and importance maps), uncertain polar
winds, point-mass ballistics, and multihop radio connectivity. Effective
policies are learned rapidly through a model-based DRL approach, the
\emph{footprint world model} (FWM), which fits compact models only for probe motion and landing drift while evaluating
survival, connectivity, and coverage directly from known physical rules.
Measuring guaranteed importance (weighted-surface value covered at 90\%
confidence) across over 3\,000 unseen terrains, FWM outperforms the strongest
hand-designed controllers by 30\% on average and 47\% on the worst tenth. By contrast, DreamerV3, a state-of-the-art DRL
agent that infers network formation from images and scalar rewards, slightly
trails those controllers, whereas FWM surpasses it by 44\% using under
one-thirtieth of its 13.5-million-step training budget.

\end{abstract}


\end{frontmatter}

\section{Introduction}
\label{INTRODUCTION}

\begin{figure}[tb]
    \centering
    \newcommand{\myfigheight}{2.9cm}
    \begin{subfigure}[t]{0.33\linewidth}
        \centering
        \includegraphics[height=\myfigheight]{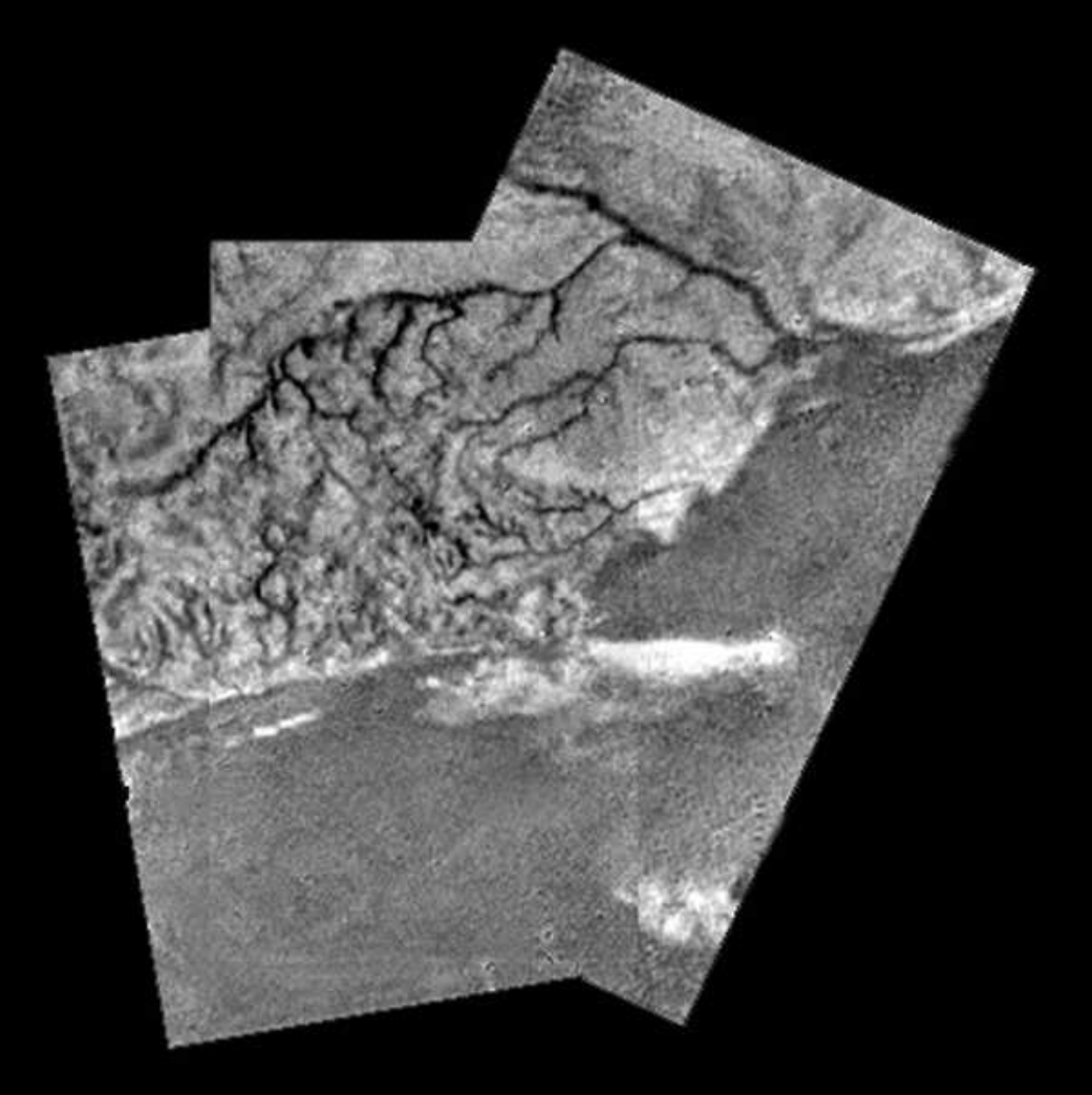}
        \caption{16.2 km altitude}
    \end{subfigure}\hfill
    \begin{subfigure}[t]{0.33\linewidth}
        \centering
        \includegraphics[height=\myfigheight]{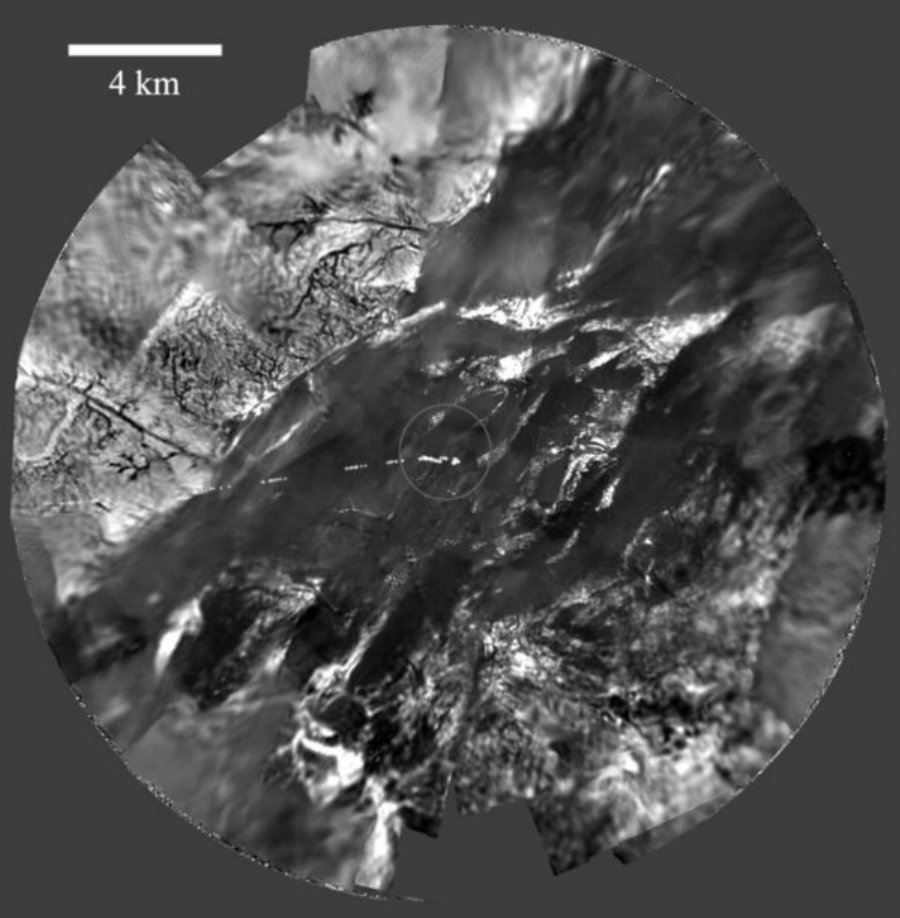}
        \caption{8 km altitude}
    \end{subfigure}\hfill
    \begin{subfigure}[t]{0.29\linewidth}
        \centering
        \includegraphics[height=\myfigheight]{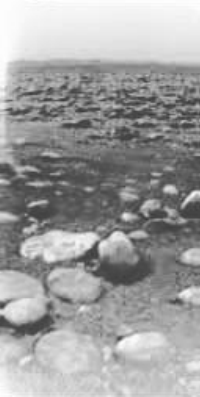}
        \caption{Landing}
    \end{subfigure}
\caption{Huygens DISR images: (a) dendritic drainage and (b) shoreline-like
boundaries during the descent; (c) water-ice cobbles at the landing site.
Credits: ESA/NASA/JPL/University of Arizona.}
   \label{FIGHUYGENS2}
\end{figure}

Saturn’s largest moon, Titan, possesses a dense atmosphere, abundant
hydrocarbon lakes and seas, and complex organic chemistry. These
characteristics make Titan a unique environment beyond Earth for studying
prebiotic chemical processes \cite{Horst2017Titan}. The Voyager~1 flyby in
November 1980 returned featureless images because of the moon’s thick haze but
revealed rich organic compounds in the atmosphere and established Titan as a
major target in the solar system.  This effort continued in 2004, when the
Cassini--Huygens mission arrived at Saturn. The Huygens probe entered Titan’s
atmosphere on January 14, 2005, and conducted detailed observations during its
descent and on the surface. Haze obscured the ground down to an altitude of
about 40~km, and the camera resolved the terrain at tens of meters per pixel
only in the final 16~km \cite{Karkoschka2007DISR} (Fig.~\ref{FIGHUYGENS2}).
After landing, Huygens revealed rounded water-ice
pebbles and evidence of methane-driven fluvial activity
\cite{Tomasko2005Nature}. These measurements transformed our understanding of
Titan, yet they came from a single descent and landing site.

To overcome this single-site limitation, the conventional approach uses mobile
platforms. On Mars, the Curiosity and Perseverance rovers have traversed
kilometers of terrain, and the Ingenuity helicopter demonstrated powered flight
in the thin Martian atmosphere. On Titan, NASA’s Dragonfly rotorcraft lander is
expected to arrive in the mid-2030s and fly more than 100~km during its mission
\cite{Barnes2021Dragonfly}. A complementary strategy, studied in this work, is
the deployment of distributed Internet of Things (IoT) mesh sensor networks
consisting of large numbers of simple, self-coordinating nodes and a few
gateways scattered during atmospheric descent. This architecture trades the
depth of a single sophisticated instrument for the breadth of simultaneous,
coordinated measurements across many locations, including hard-to-reach
terrain, and eliminates the risk of a single point of failure
\cite{Rossi2025PSJ}. Nodes relay measurements across the mesh to the
gateways, which manage the network and forward data to mission control
(Section~\ref{MISSIONOVERVIEW}).

Ideally, such a deployment would be planned years ahead using maps and data
from prior orbiters, landers, and Earth-based observations. On Titan, this is
only partially feasible. The dense, hazy atmosphere, evolving methane
hydrology, and limited sub-kilometer topographic data preclude a precise
pre-mission layout, so fine-grained deployment decisions must be made during
descent as terrain and atmospheric information become available. On Mars, the
Mars 2020 Lander Vision System faced a related problem, using fixed rules to
select a landing site during final descent from several predefined safe zones
in the target area \cite{Johnson2022LVS}. The Titan scenario is far more
complex because node and gateway releases must be coordinated to form a
connected network over scientifically valuable terrain within a 20 to 30~min
decision window during the final descent from about 15~km to the ground. In
addition, the deployment can be controlled only partially because the probe has
limited control authority under uncertain winds. Guidance and release decisions
are also irreversible, leaving each node's landing point unpredictable and
impossible to correct.

Navigation and release decisions could be computed online by an
optimizer, but computation times are prohibitive because
evaluating each candidate plan requires integrating ballistic trajectories and
assessing network connectivity and coverage via Monte Carlo simulation. Because
the problem evolves continuously during descent, the optimal
release plan over the remaining trajectory would have to be recomputed at every
decision interval (tens of seconds). This requirement
renders online optimization infeasible, even with metaheuristics. By
contrast, fixed-rule reference controllers easily meet this real-time
constraint, though they do not generalize beyond their tuning
conditions.

Reinforcement learning (RL) addresses these limitations by matching the
real-time speed of fixed-rule controllers while producing effective
solutions that account for the remainder of the descent. Specifically, from
many simulated descents, RL learns a \emph{policy} that maps the probe's state
and observations (the terrain, its scientific importance, the wind, and the
remaining nodes) to an action in a single forward pass. Because terrain maps
are processed by deep neural networks, this naturally leads to
deep RL (DRL).

Among the strongest general DRL agents are world-model agents, which learn a
model of the environment and train their policy on simulated trajectories, with
DreamerV3 as a leading example \cite{hafner2023dreamerv3}. In
this problem, however, the terrain map, the underlying physics, and the rules
governing how landed elements form a connected network are already known.
Learning all of them from images requires a large number of decision steps in
the full simulator, each computationally expensive because scoring a release
involves a Monte Carlo analysis of the ground network. To overcome this
limitation, we propose the \emph{footprint world model} (FWM), a world-model
agent built on the physics and geometry of the deployment rather than learned
from scratch. FWM fits compact models to the simulator only for probe motion
and node landing drift, while computing connectivity and scientific coverage
directly from the known deployment rules. The policy is trained offline on millions of fast
descents generated by this simplified model, which requires only a few thousand
descents in the full simulator to fit and periodically update. FWM is thus a
form of model-based RL with a physical model, in the spirit of physics-informed
machine learning \cite{Karniadakis2021PIML,Ramesh2023PIMBRL}. When evaluated on
unseen test terrains, FWM captures 30\% more guaranteed importance on average
and 47\% more on the 10\% most difficult terrains than the strongest hand-designed
controllers, and 44\% more on average than DreamerV3, which slightly trails
those controllers despite consuming more than 30 times as many simulator
decision steps as FWM.

In summary, the main contributions of this paper are:

\begin{itemize}
\item The formulation of real-time IoT exploration network deployment during a
single descent as a sequential decision problem under uncertainty.
\item A procedural Titan simulation environment comprising synthetic terrain,
importance maps, and winds.
\item A probe and node model based on the mission goals.
\item A DRL formulation of the deployment, defining observations, joint
maneuver and release actions, and a reward based on deployed ground-network
quality.
\item The footprint world model, a model-based DRL agent built on the physics
and rules of the deployment, which outperforms both hand-designed controllers
and DreamerV3 at a fraction of its training budget.
\end{itemize}

Section~\ref{RELATEDWORK} reviews related work, Sections~\ref{MISSIONOVERVIEW}
to~\ref{RLCONTROL} describe the mission, the models, and the agents,
Section~\ref{EXPERIMENTS} presents the results, and Section~\ref{CONCLUSION}
concludes the paper.

\section{Related work}
\label{RELATEDWORK}

The history of sensor fields seeded from the air begins with military
surveillance missions. Starting in 1967, Operation Igloo White dropped
approximately 20,000 acoustic and seismic sensors along the Ho Chi Minh Trail,
each communicating only with overhead aircraft \cite{Correll2004}. An early
air-dropped, self-organizing ground sensor network was deployed by a UAV in
2001, consisting of six motes that formed a multihop network to track vehicles
\cite{Pister2001Palms,Corke2004ICRA}.

Beyond Earth, multi-point planetary concepts have traditionally relied on
pre-targeted delivery rather than adaptive deployment, from early
two-penetrator missions such as Deep Space~2 \cite{Smrekar1999,JPL2000MPLDS2}
to Martian surface networks with pre-launch site selection
\cite{Harri2017MetNet} and multi-probe Titan concepts targeting fixed entry
corridors \cite{Nixon2019TEAM}. A recent JPL assessment of distributed
instruments identifies descent-and-landing placement
as a key research priority \cite{Rossi2025PSJ}. Along this direction,
several concepts seed many nodes from the air and let the wind carry them,
ranging from wind-dispersed networks for Mars
\cite{Davoodi2012GOWON} to ChipSat swarms released during entry at Titan
\cite{Umansky2021Frontiers} and battery-free devices flown on Earth
\cite{Iyer2022Nature}. Closest to our work is a JPL study that releases a swarm
of 100 to 1000 nodes from the back shell of a Mars spacecraft during entry,
descent, and landing, choosing the release instant, angle, and speed to match a
desired surface distribution while keeping the communication graph connected
\cite{Bandyopadhyay2019IAC}. PHALANX fires expendable sensors from a rover or a
flyover at locations chosen on site \cite{Dille2020PHALANX}, whereas a Martian
co-delivery study releases several small landers from a single carrier before
entry and estimates their ground footprint via Monte Carlo simulation
\cite{Albert2023JSR}. None of these approaches determines releases during
descent based on the observed terrain and the network already deployed.

For large uniform layouts, random network and percolation theory give
node-density and radio-range thresholds \cite{GuptaKumar1999}. For finite deployments, landing uncertainty is handled
by bounding the worst case \cite{Vu2011} or by Monte Carlo simulation
\cite{Albert2023JSR}. In airdrop planning, release points are typically chosen
before flight to maximize an expected score under a landing-dispersion model,
ranging from Gaussian scatter around each drop point
\cite{ValesAlonso2013846,ParradoGarcia2017TAES} to drift under an uncertain wind
profile \cite{Leonard2020JGCD,Shek2024IROS}. By contrast, our method adapts its
decisions during descent and maximizes a low quantile of the deployment score
instead of its mean, favoring reliable coverage even under adverse conditions
(Section~\ref{MONTECARLO}).

Unlike uniform-coverage criteria, our deployment score weights
scientifically valuable locations through an importance map. Prior work has incorporated importance
into node placement in limited forms, such as the information expected
from a sensor at each location \cite{Krause2008JMLR}, which Shek et al.\ apply
to drone-dropped sensors \cite{Shek2024IROS}. We previously proposed a
scientific-value map to optimize lunar sensor survey layouts, though solving a
single layout offline required days of computation
\cite{ParradoGarcia2017TAES}. Both \cite{Shek2024IROS} and
\cite{ParradoGarcia2017TAES}, however, plan over a map known before
flight, whereas here all planning data become available only at the start of
final descent (Section~\ref{MAPGENERATION}).

Deep reinforcement learning (DRL) has been applied to other spaceflight
problems, including powered descent guidance for a single lander
\cite{Furfaro2020ActaZEMZEV,Gaudet2020ActaMetaRL} and launcher stages
\cite{Iafrate2025Acta}. Recent work selects landing sites online from a hazard
map \cite{Scorsoglio2025NCA}, and learned policies have been executed on
flight-like hardware \cite{Wilson2022Acta}. Guided descent at Titan has been
studied through dynamics modeling and convex optimal control without
learning \cite{Quadrelli2019Aero,Mazouz2021SciTech}. On Earth, DRL steers
parafoils to a target point in wind \cite{Wei2024AeroConf}. In IoT sensor
networks, DRL has been used to redeploy mobile nodes after an initial random
placement \cite{Zhou2025SciRep}, instead of planning the initial deployment itself. To
our knowledge, no learned policy has been applied to the partially controlled
navigation and airborne release of a sensor network as addressed here.

\section{Mission overview}
\label{MISSIONOVERVIEW}

\begin{figure*}[tb] \centering
\includegraphics[width=\textwidth]{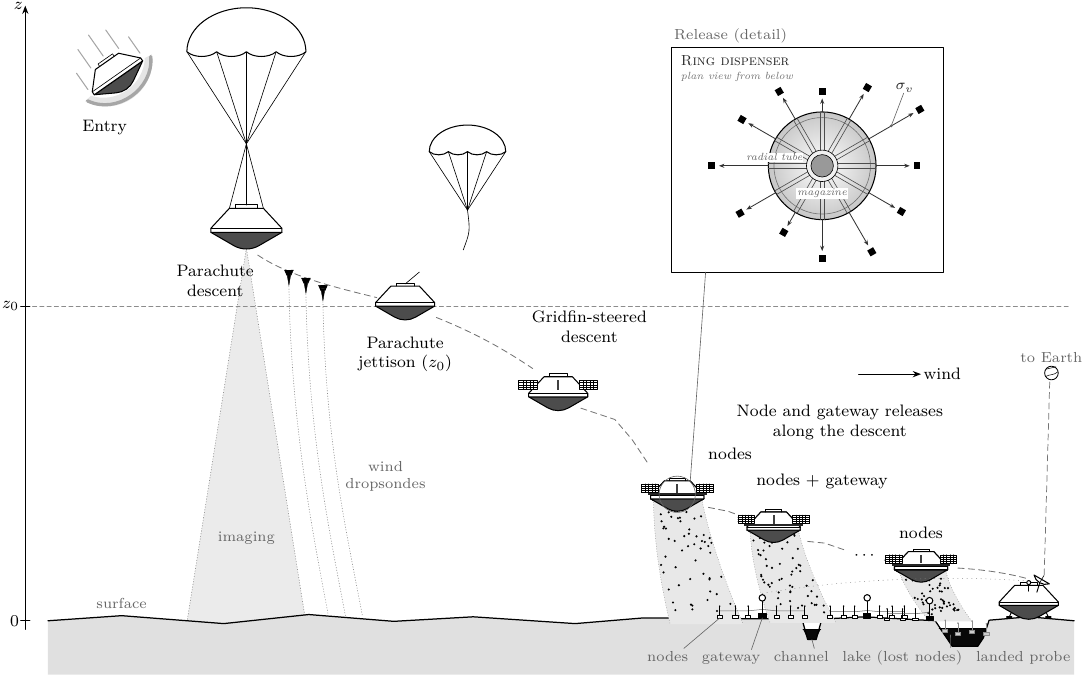} \caption{Mission
phases. During parachute descent, the probe images the terrain and releases wind
sondes to measure the wind profile. After parachute jettison at $z_0 =
15$~km, the gridfin-steered probe is guided toward high-priority sites while
releasing nodes and gateways from a ring dispenser (inset) at selected intervals. Upon landing, surviving elements form multihop networks whose data are relayed
to Earth through the probe.} \label{FIGOVERVIEW}
\end{figure*}

Our mission concept focuses on Titan's methane cycle,
whose exchanges between liquid, land, and atmosphere occur mainly at
lake shores and require surface instruments.
These shores lie predominantly in the polar regions, which hold most of Titan's
lakes and seas \cite{Hayes2016AREPS}. The mission therefore targets
these regions in late northern summer, when the pole is sunlit for descent
imagery and circulation models and observations bound
the winds. There, the probe must seed a network of sensor nodes and gateways in
a single descent.

Titan's environment strongly conditions the deployment from release to landing.
Its atmosphere is dense and cold, at about 1.5~bar and 94~K at the surface
\cite{Fulchignoni2005Nature}. Combined with one-seventh of Earth's gravity,
this causes bodies to fall slowly, so aerodynamic drag dominates the
trajectories of both the probe and the nodes. Over the polar lakes, winds are
weak at the surface and increase with altitude \cite{Lorenz2012PSS}, so a node
drifts farther the higher it is released. Yet lake shores, the top-priority regions, are the riskiest
sites for an aerial release, because nodes are lost when they fall into
liquid.

\subsection{Mission phases}
\label{MISSIONPHASES}

Figure~\ref{FIGOVERVIEW} outlines the mission phases. \emph{Atmospheric entry}
and \emph{parachute braking}, which took about 2.5~h for Huygens
\cite{lebreton}, deliver the probe over the target polar region. Late in this phase, the main probe drops \emph{wind sondes} that fall ahead of
it to provide an approximate wind profile for the target region
(Section~\ref{WINDSONDES}). The probe then enters the \emph{navigation and
deployment} phase at parachute jettison ($z_0 \approx 15$~km). This altitude balances two requirements. First, the
terrain must already be resolved at tens of meters per pixel
(Fig.~\ref{FIGHUYGENS2}, Section~\ref{PROBEHW}). Second, the probe must be in a
regime where its gridfins are effective, leaving enough
time to navigate toward the target sites. Under the reference mission
parameters (Table~\ref{TABPARAMS}), this phase lasts about 30~min and ends when
the probe lands. The \emph{operation} phase then begins, planned for
at least one Titan day ($\sim$16 Earth days), which sizes the
batteries and node heating.

\subsection{The deployment problem} \label{REQUIREMENTS}

During descent, the probe must release $N$ nodes and $M$ gateways (specialized
nodes that forward data to the landed probe). Their number and capacities are
constrained by the probe's payload mass and volume limits
(Table~\ref{TABPARAMS}), which allow for 150 nodes of 1~kg and 10 gateways of
5~kg in the reference mission (Section~\ref{NODEHW}). At regular control
intervals $\Delta t_c$ during descent, the probe selects its steering and
decides whether to release nodes and gateways. After landing, the nodes form
mesh networks, \emph{i.e.}, groups of nodes that can reach at least one
gateway directly or via multihop relays. Not every node will connect. Some will land isolated and too far from
the rest, some will not survive impact, and others may fall into liquid. For
the surviving nodes, the networks are limited by the short range of their
links, a few hundred meters (Section~\ref{NETOPERATION}). The gateways use longer-range links to forward collected data
to the landed probe, which relays it to Earth. Henceforth, we call
\emph{active} those nodes whose data reach Earth through this mesh hierarchy.
The probe aims to place these networks over shores and, to a lesser extent,
over dry basins, which may correspond to former ponds
\cite{Hayes2016AREPS,Birch2019SEDRims}.

The sensing footprint of the deployed network is random. Part of this
randomness is intrinsic, arising from wind gusts, the ejection speed and
direction of each node, and node failures. The remainder stems from the probe's
limited information: it makes decisions based on a coarse terrain estimate,
knows the wind profile only approximately, and does not observe where the
released nodes actually land. The probe can therefore only approximate the
resulting footprint once all releases are complete. Because the mission allows
only a single descent, the deployment objective is not expected coverage, but
maximizing the scientific importance achieved even under adverse realizations
(Section~\ref{MONTECARLO}).

\subsection{Probe} \label{PROBEHW}

We consider a Dragonfly-class lander. For reference, Dragonfly will land a
rotorcraft of about 950~kg and 3.85~m across \cite{NASA_DragonflyFactsheet}.
Our probe is slightly more compact, with a reference mass of 900~kg at $z_0$, a
drag area of 6~m$^2$, and a body about 2.8~m across (Table~\ref{TABPARAMS}). Of
this mass, 200~kg (22\%) consists of the nodes and gateways. Their combined
volume is about 110~L, whereas the full assembly including the dispenser tubes
occupies roughly 1~m$^3$ (13\% of the body volume). The probe has no
propulsion. It steers using the lateral force generated by four gridfins,
limited to at most a fraction $(L/D)_{\max}$~=~$0.4$ of its drag. With the
dispenser empty and the gridfins folded, it lands at a terminal speed of about
8~m/s on deformable legs that absorb touchdown. If the probe comes down on
liquid, its sealed, buoyant hull keeps it afloat, as in Huygens
\cite{Zarnecki2005}. After landing, a UHF radio collects data from the gateways
and an X-band high-gain antenna relays it to Earth, as planned for Dragonfly. For
terrain context, the probe carries a camera in the class of Huygens' Descent
Imager/Spectral Radiometer (DISR), which near $z_0$ resolved shoreline-like
boundaries, drainage channels, and dark lowland plains. From this descent
imagery, the probe locates the shores and other high-interest sites. Through
frame-to-frame stereo, it also estimates the relief coarsely
\cite{Soderblom2007DISR}, which is sufficient to identify the basins where
liquid ponds. A radar altimeter, as carried by Huygens, measures the height of
each release above the ground.

\subsection{Wind sondes}
\label{WINDSONDES}

The wind sondes provide an estimate of the wind profile, which is needed to
approximate the release footprint. They
should be designed to fall fast enough to reach the ground before the probe
begins releasing the nodes. For reference, assuming a ballistic coefficient of
about 900~kg/m$^2$, they would fall more than twice as fast as the un-parachuted
probe. The probe would release them from an altitude of about 20~km and track
their range and direction in 60~s windows, using their drift to build a model of
the wind profile below before the parachute is jettisoned at $z_0$. We assume an error
of 1~m/s for this profile, comparable to what the Huygens Doppler Wind
Experiment achieved from Earth \cite{Bird2005}. On Earth, dropsondes released
from aircraft measure wind profiles routinely \cite{Hock1999BAMS}. Multi-sonde
atmospheric concepts have also been proposed for Titan \cite{Nixon2019TEAM}.

\subsection{Nodes and gateways} \label{NODEHW}

\begin{figure}[tb] \centering
\includegraphics[width=\linewidth]{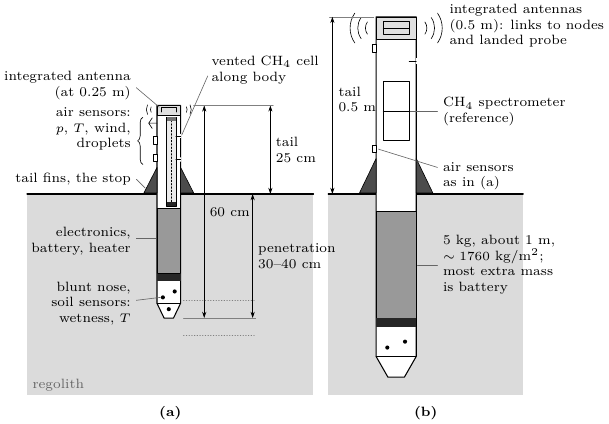} \caption{Finned-dart
elements (diameters exaggerated $\times 2$). (a) Sensor node (1~kg), with soil
sensors in the blunt nose, a vented CH$_4$ cell along the body, and air
sensors and antenna held 25~cm above ground by the tail fins. (b) Gateway
(5~kg), with its CH$_4$ spectrometer and longer tail, at the same scale.} \label{FIGNODEDART}
\end{figure}

The nodes must be small and light, survive aerial release and landing, and then
operate for at least one Titan day. We propose a finned dart design with a
target mass of 1~kg and a length of about 60~cm (Fig.~\ref{FIGNODEDART}). This
mass is divided roughly among instruments and communications (20\%), structure
(30\%), and batteries and thermal insulation (50\%). The aim is for the darts
to penetrate the ground upon landing so that the nose-mounted soil sensors
reach the soil while the antenna and air sensors on the tail remain upright.
With a ballistic coefficient of about 1000~kg/m$^2$ (a terminal speed near
23~m/s at the surface) and a blunt nose, we assume a design penetration of 30
to 40~cm into damp soil similar to that at the Huygens landing site, where the
slower parachute lander left a 12~cm depression
\cite{Zarnecki2005,Schroeder2012PSS}. The tail fins act as a stop, leaving the
tail, along with the antenna and the required instruments, about $25$~cm above
the ground. The trade-off is that a dart is lost if it lands on hard surfaces
(e.g., the 10--15~cm cobbles observed at the Huygens site
\cite{Tomasko2005Nature}) or in liquid. Any node that falls into liquid is
considered lost, while a fraction $p_f$ of those landing on solid ground (e.g.,
15\% in our nominal model) is also assumed to fail.

Each node should measure the variables required for shore science: air
pressure, temperature, methane humidity, and wind, as well as soil wetness and
temperature. Thermistors, MEMS barometers, and thermal or ultrasonic
anemometers could measure the air properties, while a vented absorption cell
along the dart body, paired with a 1.65~$\mu$m laser diode, could measure
methane, which accounts for about 6\% of the atmosphere near the surface
\cite{Niemann2010JGR}. Each node measures at a single point, around which shore
pressure, temperature, humidity, and wind remain strongly correlated.
Its measurements represent the terrain within a
\emph{sensing} distance $R_s \approx 100$~m.

The gateways follow the same finned-dart design at $m_g$~$\approx$~$5$~kg, with
a longer body that raises their antennas at least 50~cm above the ground
(Fig.~\ref{FIGNODEDART}b). Most of this additional mass is allocated to the
battery required to power their long-range link over at least one Titan day,
while the remaining mass can accommodate reference instruments such as a
methane spectrometer. As with the nodes, we assume that a fraction $p_{f,g}$ of
the gateways (5\% in our model) fails upon landing.

\subsection{Network operation} \label{NETOPERATION}

Once landed, the network alternates cold sleep with short wake-ups
shared by all nodes. Keeping nodes warm and awake all Titan day
would require a battery much heavier than the node itself. Instead, they wake
every few hours, about 60 times per Titan day, to heat their batteries and
electronics, take measurements, and transmit data. Depending on thermal
insulation and minimum cell operating temperature above 94~K, each
wake-up requires one to several watt-hours, sizing the
battery pack to a few hundred grams of cells. Common wake-up times also let
nodes relay each other's data.

For communication, we assume low-power sub-GHz terrestrial IoT radios (e.g., of
the SX1276 LoRa class). With node antennas only 0.25~m above the surface, the
first Fresnel zone extends into the ground, placing the links in a near-ground
propagation regime rather than free space. We set the inter-node range to
$R_c = 200$~m, at which a two-ray ground-reflection model still
provides a margin of nearly 40~dB above receiver sensitivity. This margin
accounts for effects omitted by the model, such as diffraction and shadowing
over terrain relief and rocks. The gateways, with antennas raised at least
50~cm above the ground and higher transmit power, maintain a similar link
margin at $R_g$~=~$500$~m. A second, higher-power UHF radio enables a gateway
to reach the landed probe at distances up to about 10~km, or to reach another
gateway that relays its data. Including short measurement bursts at each
wake-up and gateway spectra, the 10 to 20~MB of data generated by the network
per Titan day is easily accommodated by these links. The deployment should
therefore disperse the nodes so that their sensing areas do not overlap, while
keeping each node within radio range of the network.

\subsection{Ejection mechanism} \label{EJECTION}

We consider an ejection mechanism that expels a small number of nodes $N_r$ in
each release interval (5 nodes per $\Delta t_c = 20$~s release interval in our
nominal model, plus an optional gateway from dedicated larger tubes). It could
be implemented, for example, using one spring-loaded tube per element arranged
radially around the probe (shown in Fig.~\ref{FIGOVERVIEW}), ejecting the
elements uniformly in azimuth without requiring reloading between releases. At
ejection speeds of a few meters per second (a scale $\sigma_v$ of 5~m/s in our
nominal model), launching each node requires a few tens of joules,
corresponding to a strong yet feasible spring. This value of $\sigma_v$ is
selected for compatibility with the sensing model in Section~\ref{NODEHW}, as
detailed in Section~\ref{SENSORDISTRIBUTION}.

\section{Scenario generation}

\label{SIMULATIONENVIRONMENT}
\begin{figure*}[tb]
  \centering
  \captionsetup[subfigure]{skip=2pt}
  \newcommand{\pipepw}{0.235\textwidth}
  \begin{subfigure}[t]{\pipepw}\centering\vspace{0pt}
    \includegraphics[width=\linewidth,trim=0 38.5pt 73.59pt
    7pt,clip]{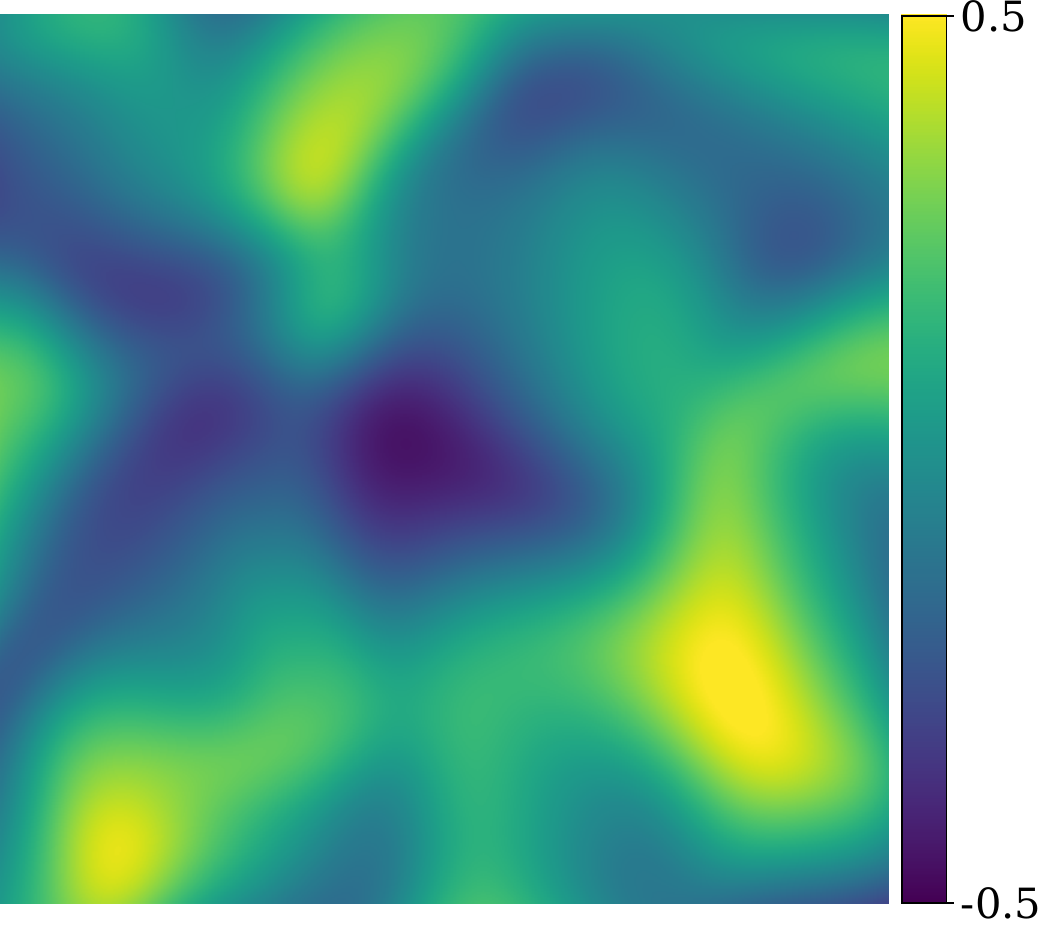}\\[1pt]
    \includegraphics[width=\linewidth]{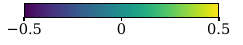}
    \caption{Base noise}
  \end{subfigure}\hfill
  \begin{subfigure}[t]{\pipepw}\centering\vspace{0pt}
    \includegraphics[width=\linewidth,trim=0 26.6pt 0
    0,clip]{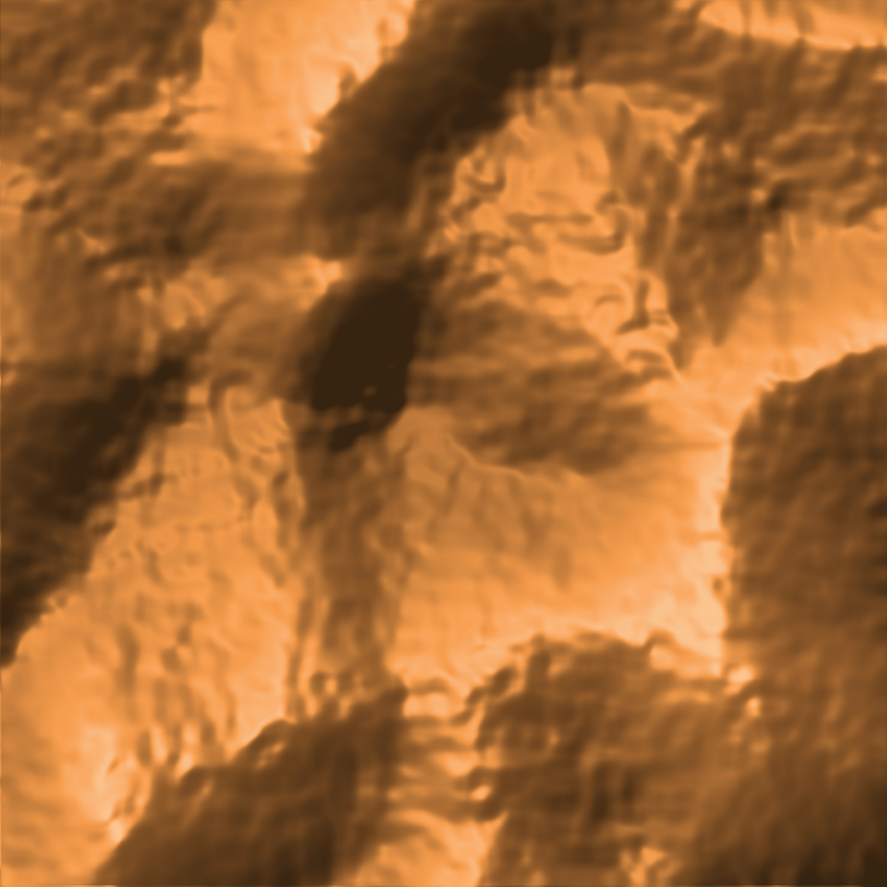}\\[1pt]
    \rule{0pt}{0.76cm}
    \caption{Relief before adding features}
  \end{subfigure}\hfill
  \begin{subfigure}[t]{\pipepw}\centering\vspace{0pt}
    \includegraphics[width=\linewidth,trim=0 38.5pt 66.83pt
    7pt,clip]{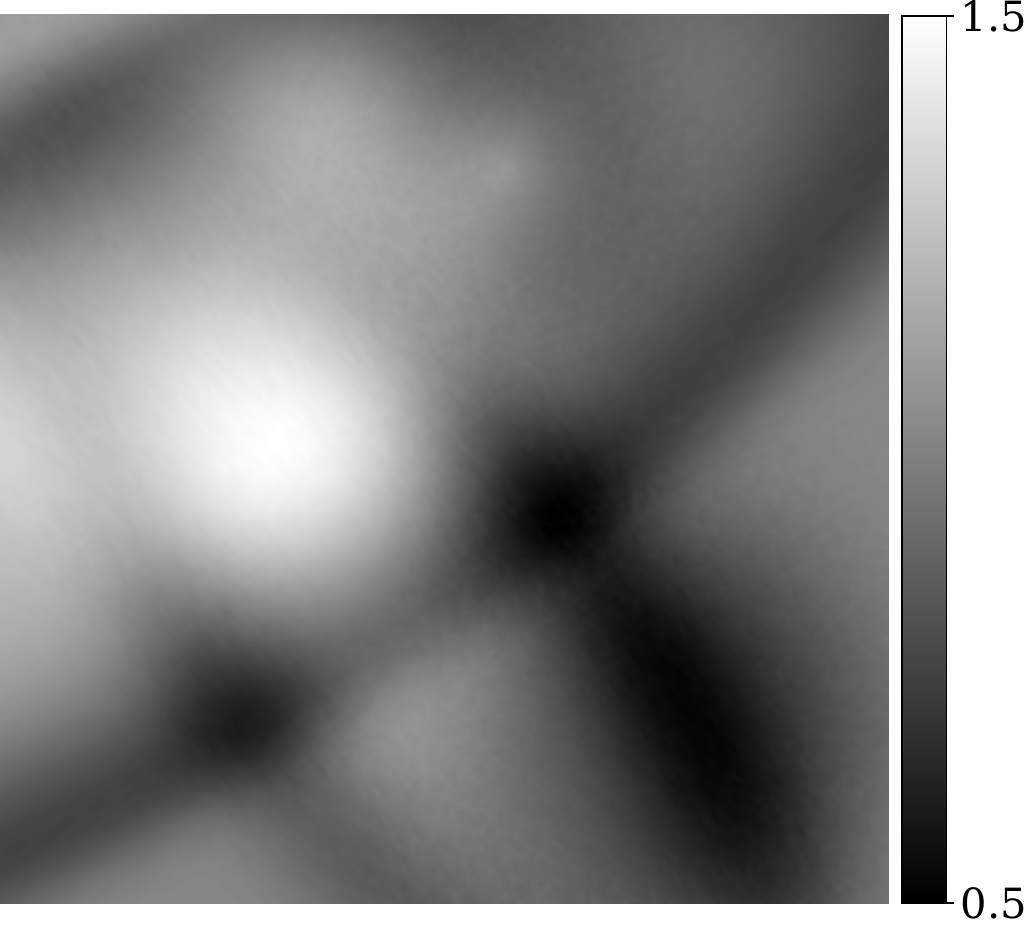}\\[1pt]
    \includegraphics[width=\linewidth]{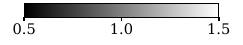}
    \caption{Basin and
    plateau mask}
  \end{subfigure}\hfill
  \begin{subfigure}[t]{\pipepw}\centering\vspace{0pt}
    \includegraphics[width=\linewidth,trim=0 11.9pt 92.67pt
    7pt,clip]{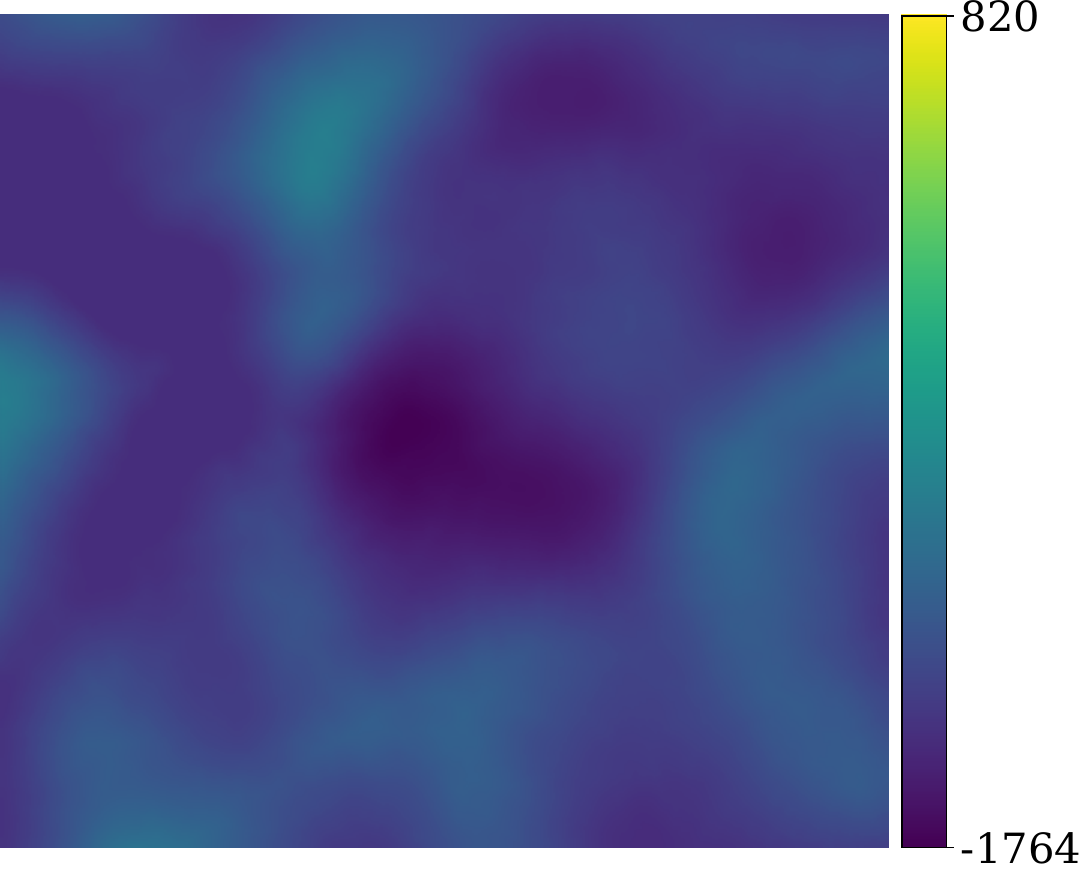}\\[1pt]
    \includegraphics[width=\linewidth]{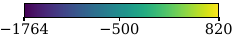}
    \caption{Final elevation
    $h$ (m)}
  \end{subfigure} \par\medskip
  \begin{subfigure}[t]{\pipepw}\centering\vspace{0pt}
    \includegraphics[width=\linewidth]{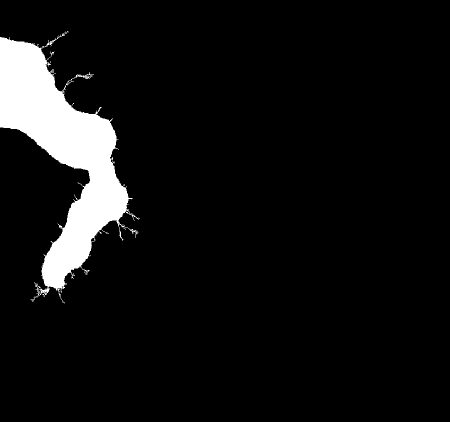}\\[1pt]
    \rule{0pt}{0.76cm}
    \caption{Liquid mask}
  \end{subfigure}\hfill
  \begin{subfigure}[t]{\pipepw}\centering\vspace{0pt}
    \includegraphics[width=\linewidth]{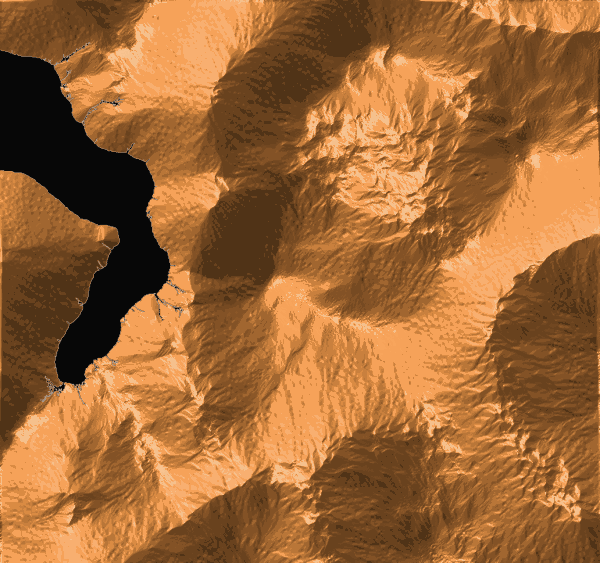}\\[1pt]
    \rule{0pt}{0.76cm}
    \caption{Relief with liquid}
  \end{subfigure}\hfill
  \begin{subfigure}[t]{\pipepw}\centering\vspace{0pt}
    \includegraphics[width=\linewidth]{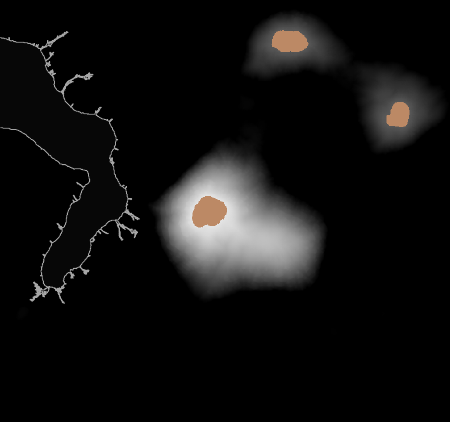}\\[1pt]
    \includegraphics[width=\linewidth]{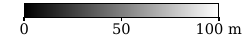}
    \caption{Dry basins and ponds (depth, m)}
  \end{subfigure}\hfill
  \begin{subfigure}[t]{\pipepw}\centering\vspace{0pt}
    \includegraphics[width=\linewidth]{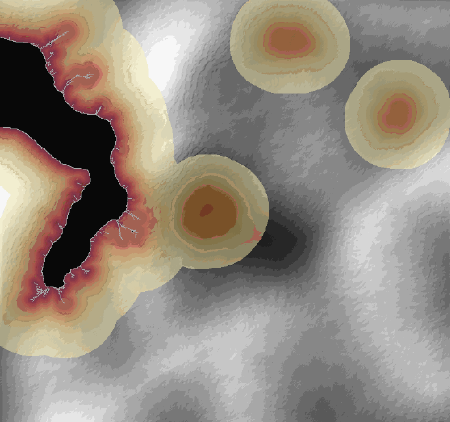}\\[1pt]
    \includegraphics[width=\linewidth]{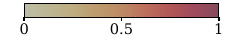}
    \caption{Importance
    $w$}
  \end{subfigure}
  \caption{Generation of a synthetic terrain, from the base
  noise (a) to the importance map (h). Panels (a)--(c) and (e) are shown at the
  4-m pixel resolution of the generator, whereas the remaining panels use the
  16-m cells of the simulator.}
  \label{FIGTERRAINGENERATION}
\end{figure*}

The probe control algorithms must be trained and compared in a simulated
environment built from the mission model in Section~\ref{MISSIONOVERVIEW}. This
environment must be representative and diverse so that policies do not merely
memorize a few oversimplified scenarios. Real data cannot provide such
diversity because the Cassini global topography lacks local detail
\cite{Corlies2017TitanDEM}. Procedural generation supplies it instead, and
training across many generated environments reduces memorization and improves
generalization \cite{Cobbe2020Leveraging}. The following subsections describe
how the terrain and wind of each scenario are generated. Table~\ref{TABPARAMS}
lists the parameters of the mission, the scenario generation, and the
simulator.

In what follows, each scenario is set in a frame with $x$ pointing east, $y$
north, and $z$ upward, so a point at altitude $z$ lies at height $z - h$ above
terrain of elevation $h(x,y)$.

\subsection{Synthetic terrain and importance}
\label{MAPGENERATION}
Each terrain is a plausible synthetic surface of size $L_x \times L_y$,
generated by a procedural pipeline. A terrain provides the elevation $h$, a binary
liquid mask (1 on liquid, 0 on land), and
the importance map $w$.

Figure~\ref{FIGTERRAINGENERATION} follows one terrain through the pipeline. The
elevation starts as multi-octave Perlin noise \cite{Perlin1985} with domain
warping, which breaks the regularity of the pattern. Its persistence and
lacunarity are drawn anew for each terrain, so the terrains also differ in
roughness. The heights are then rescaled to a vertical span drawn at random for
each terrain within the elevation bounds of the Cassini global topography
\cite{Corlies2017TitanDEM}, so the terrains also differ in the amplitude of their relief. Several
steep-walled basins or plateaus are then stamped at random positions. The basins
stand for the sharp-edged depressions of the polar lake districts
\cite{Birch2019SEDRims}, and the plateaus for the raised ground between them.
Each is a randomly sheared and scaled Gaussian mask multiplying the
elevation so the features blend into the terrain.

A hydraulic erosion pass \cite{Mei2009FastHydraulic} then carves the channels:
uniform rain runs down the local gradient, eroding steep cells and depositing
sediment in flat ones while partly evaporating at each step until the relief
settles.

The liquid mask has two sources. The first is the liquid remaining when the
erosion pass stops, before it evaporates. The second consists of lakes that
fill depressions below a set of liquid levels. Only a random fraction of these
candidate basins is filled so that terrains with similar relief can differ in
their lakes. In addition, only liquid bodies of at least 0.25~km$^2$ are
retained so that the deployment does not target the shores of small, noisy
puddles.

The importance map translates the scientific objective of
Section~\ref{MISSIONOVERVIEW} onto the terrain. On land, the importance
$w(x,y)$ of the cell at $(x,y)$ decays with its distance $d$ to the nearest
liquid source over a scale $d_0$, which sets how far inland the shoreline
remains relevant. No measurement on Titan fixes $d_0$, so we choose it such
that the importance falls to about 5\% at 1.5~km, where we assume an inland
transect from the shore ends. Dry basins (former ponds) get half that
weight, decaying similarly with distance $d_p$ to the basin floor:
\begin{equation}
  w(x,y) =
  \begin{cases}
  \max\bigl\{e^{-d/d_0},\; 0.5\,e^{-d_p/d_0}\bigr\} & \text{on land},\\
  0 & \text{on liquid}.
  \end{cases}
  \label{EQIMPORTANCEMAP}
\end{equation}
When no candidate basin reaches the 0.25~km$^2$ threshold (about a quarter of
the generated terrains), the terrain has no lakes or shoreline. In this case,
the first term in Eq.~\eqref{EQIMPORTANCEMAP} is absent, and $w(x,y) =
0.5\,e^{-d_p/d_0}$ is driven by the dry basins alone. Since $w(x,y) > 0$ on
land and $w(x,y) = 0$ only on liquid, $w$ always encodes the liquid mask.

\begin{figure}[tb]
    \centering
    \newcommand{\myfigheight}{3.6cm}
    \begin{subfigure}[t]{0.47\linewidth}
        \centering
        \includegraphics[width=\linewidth]{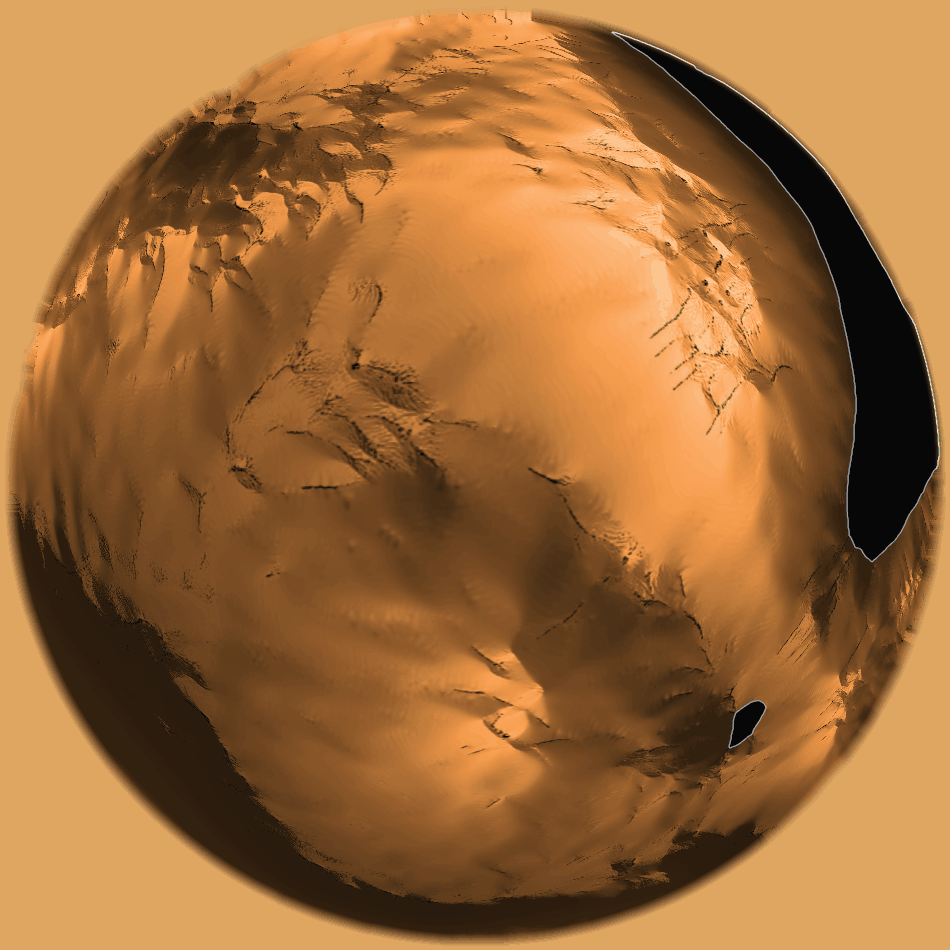}
        \caption{Synthetic, hemispherical view}
    \end{subfigure}\hfill
    \begin{subfigure}[t]{0.47\linewidth}
        \centering
        \includegraphics[width=\linewidth]{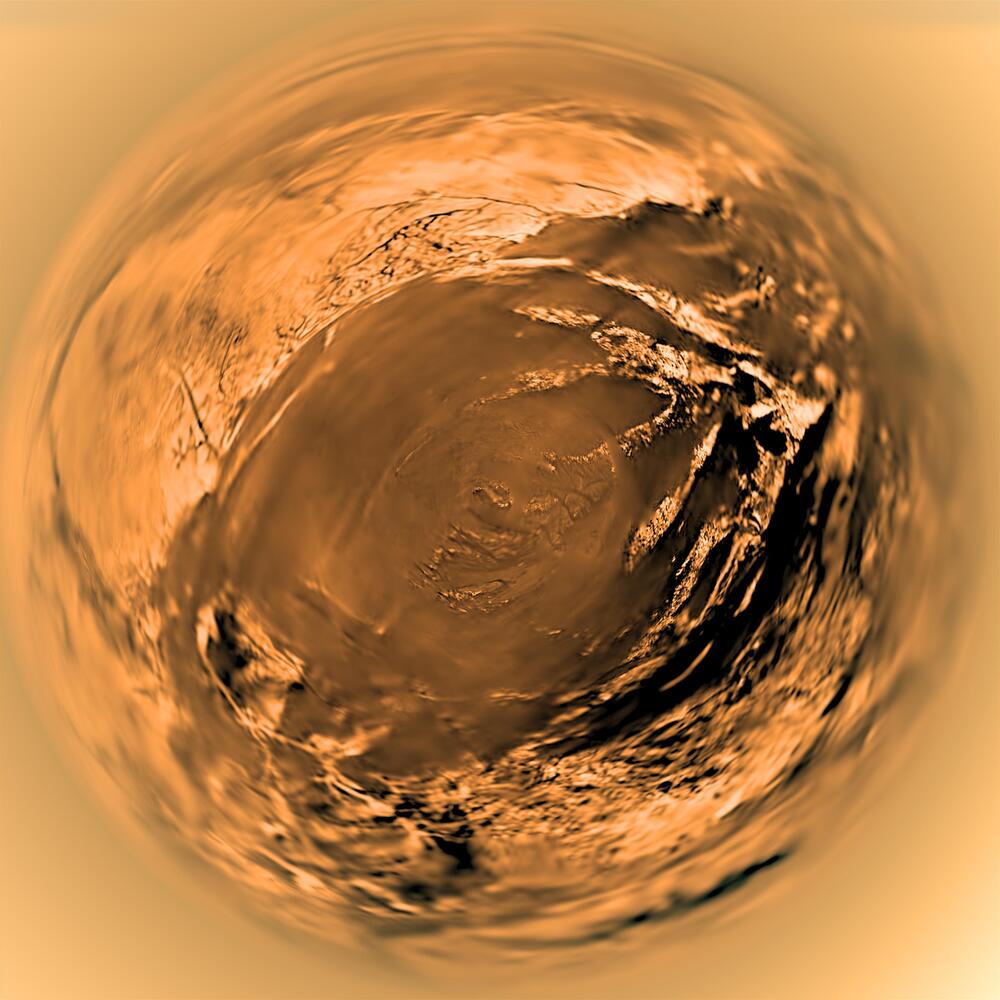}
        \caption{Huygens DISR, $\sim$5~km}
    \end{subfigure}

    \vspace{0.5em}
    \begin{subfigure}[t]{0.47\linewidth}
        \centering
        \includegraphics[width=\linewidth]{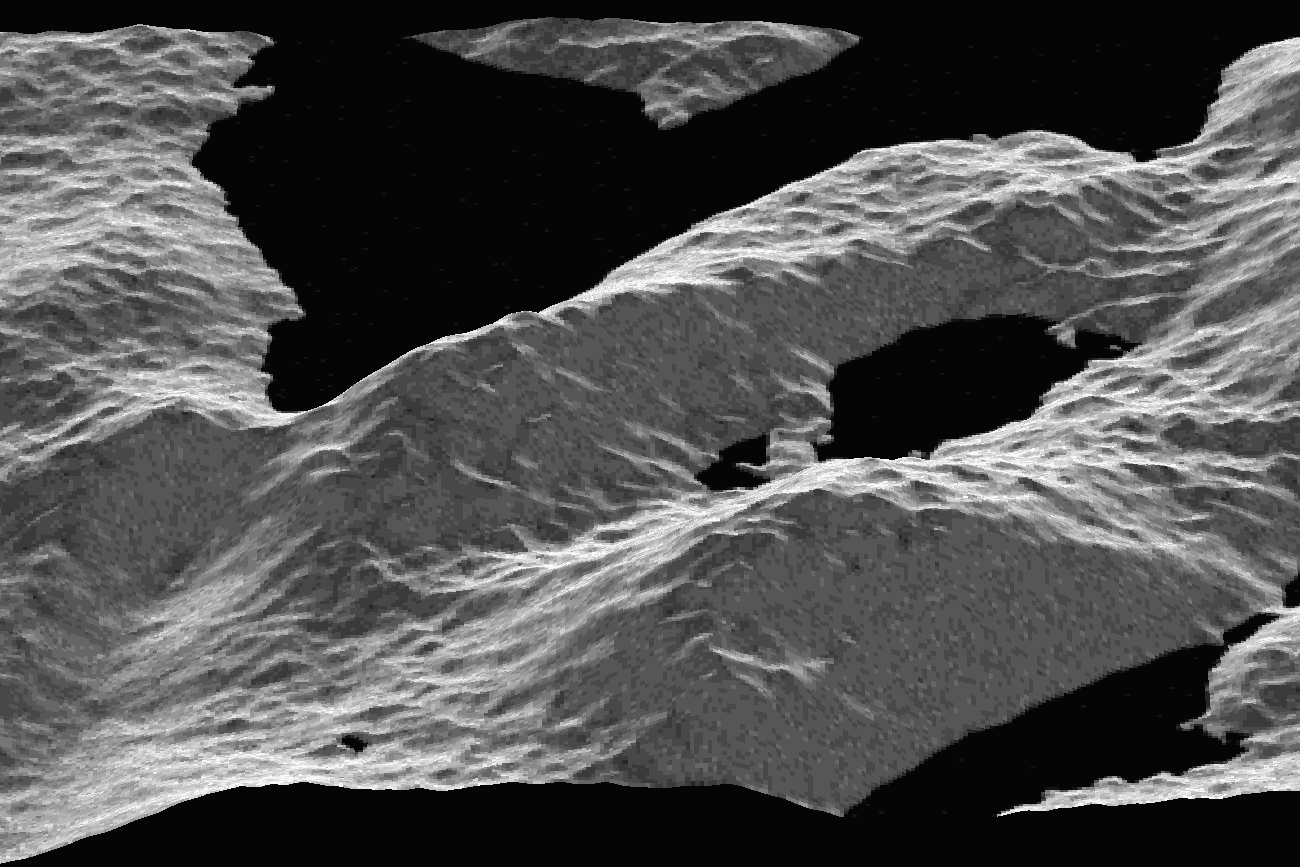}
        \caption{Synthetic, oblique view}
    \end{subfigure}\hfill
    \begin{subfigure}[t]{0.47\linewidth}
        \centering
        \includegraphics[width=\linewidth]{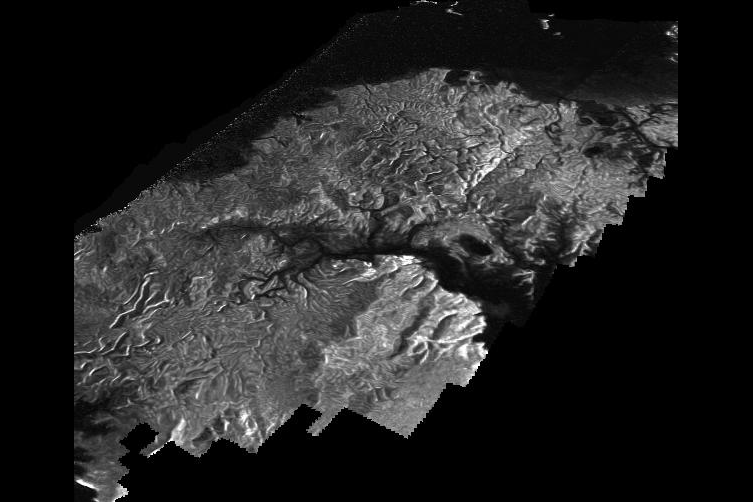}
        \caption{Cassini SAR, Kraken Mare shore}
    \end{subfigure}
    \caption{Synthetic terrains (a, c) versus Huygens DISR imagery at
    $\sim$5~km (b) and Cassini SAR of the Kraken Mare shore (d). Credits: (b)
    ESA/NASA/JPL/Univ.\ of Arizona; (d) NASA/JPL-Caltech/ASI.}
    \label{FIGFISHEYE}
\end{figure}

\begin{figure}[tb]
    \centering
    \captionsetup[subfigure]{skip=2pt}
    \begin{subfigure}[t]{0.48\linewidth}\centering\vspace{0pt}
        \includegraphics[width=\linewidth]{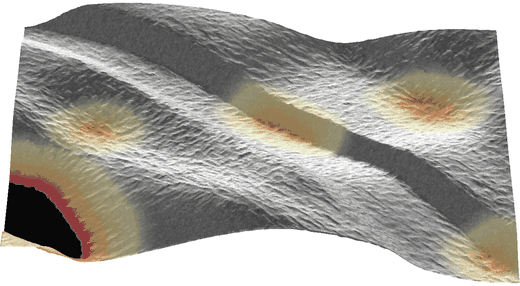}
        \caption{Corner lake and dry basins}
    \end{subfigure}\hfill
    \begin{subfigure}[t]{0.48\linewidth}\centering\vspace{0pt}
        \includegraphics[width=\linewidth]{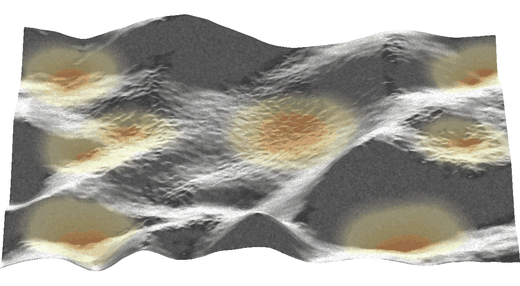}
        \caption{Dry basins only, without lakes}
    \end{subfigure}
    \par\smallskip
    \begin{subfigure}[t]{0.48\linewidth}\centering\vspace{0pt}
        \includegraphics[width=\linewidth]{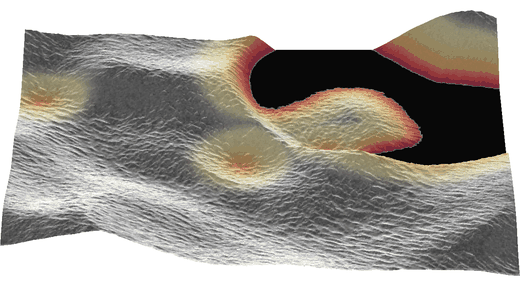}
        \caption{Lake with an indented shore}
    \end{subfigure}\hfill
    \begin{subfigure}[t]{0.48\linewidth}\centering\vspace{0pt}
        \includegraphics[width=\linewidth]{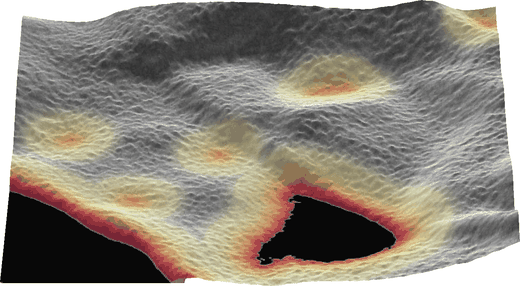}
        \caption{Marginal sea and enclosed lake}
    \end{subfigure}\\[4pt]
    \centering
    \begin{minipage}[c]{0.333\columnwidth}\centering\scriptsize
        importance $w$\\[-1pt]
        \includegraphics[width=\linewidth]{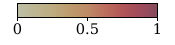}
    \end{minipage}\hspace{1.5em}
    \begin{minipage}[c]{0.18\columnwidth}\centering\scriptsize
        \textcolor{liquidblack}{\rule{1.5em}{1ex}}\ liquid
    \end{minipage}
    \caption{Four generated terrains in oblique view ($\times 4$ vertical
    exaggeration), showing importance $w$ in color and liquid in black.}
    \label{FIGIMPORTANCE}
\end{figure}

The pipeline generates the elevation and the liquid mask at a horizontal
resolution of 4~m per pixel. Both are then downsampled to $16 \times 16$~m
cells, the resolution at which the simulator computes node landings, the
network, and its coverage. Specifically, a cell is marked as liquid if any of
its pixels is liquid, and the importance is computed directly at the cell
level.  Approximately $31\,000$ terrains are generated in total and randomly
split into $90\%$ for training and $10\%$ for testing. Figure~\ref{FIGFISHEYE}
compares generated terrains with Huygens and Cassini images, while
Fig.~\ref{FIGIMPORTANCE} shows four examples spanning
lakes and dry basins.

\subsection{Atmospheric wind model}
\label{WINDMODEL}

Titan's wind is mainly zonal \cite{Lorenz2012PSS}. It blows along the parallels
with an eastward component $u_x$ that increases with altitude, whereas its
meridional component $u_y$, along the meridians, remains within a few meters
per second in the lower atmosphere \cite{Karkoschka2007DISR,Lorenz2012PSS}.
Both components depend on the altitude $z$. We model the wind as horizontal,
$\vec{u} = (u_x, u_y, 0)$. The atmosphere also enters the model through its
density, which decays with altitude as $\rho(z) = \rho_0 e^{-z/H}$.

In each scenario, the wind comprises two parts:
\begin{equation}
  \vec{u}(z) = \underbrace{\vec{u}_s(z)}_{\text{known profile}}
  + \underbrace{\vec{b}(z) + \vec{n}(z)}_{\text{unknown}} .
  \label{EQWINDTOTAL}
\end{equation}
Here $\vec{u}_s$ is the sonde profile
(Section~\ref{WINDSONDES}), and the unknown error comprises bias $\vec{b}$
and turbulence $\vec{n}$.

\begin{figure}[tb]
    \centering
    \captionsetup[subfigure]{skip=2pt}
    \begin{subfigure}[t]{0.50\linewidth}\centering\vspace{0pt}
        \includegraphics[width=\linewidth]{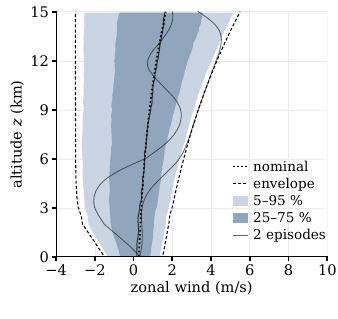}
        \caption{}
    \end{subfigure}\hspace{0.03\linewidth}
    \begin{subfigure}[t]{0.22\linewidth}\centering\vspace{0pt}
        \includegraphics[width=\linewidth]{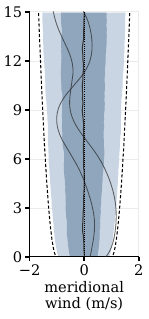}
        \caption{}
    \end{subfigure}
    \caption{Wind profiles $\vec{u}_s$ drawn within the polar envelope up
    to $z_0 = 15$~km \cite{Lorenz2012PSS}: (a) zonal component, with nominal
    curve (dotted), limits (dashed), 25--75\% and 5--95\% bands (2\,000 draws),
    and two sample profiles; (b) meridional component within its bound.}
    \label{FIGWINDPROFILES}
\end{figure}

The profiles are drawn within the design envelope of the polar summer
\cite{Lorenz2012PSS}. Its nominal curve and its two limits are logistic
functions of the altitude, which rise from the surface to an asymptotic speed
aloft. At each altitude, the zonal profile lies at a random point between the
limits, which varies smoothly with altitude, so it always stays within the
envelope. The meridional one is drawn in the same way within a symmetric bound.
In the boundary layer, below 2~km above the ground, the zonal profile blends
linearly toward a ground value (Fig.~\ref{FIGWINDPROFILES}).

Both unknown terms are altitude-correlated random processes built via a
first-order Dryden filter \cite{milstd1797a}. The bias has the sonde standard
deviation $\sigma_b = 1$~m/s and is drawn once per scenario. The turbulence has
the rms $\sigma_n$ measured by Huygens in the lowest kilometers
\cite{Lorenz2017Icarus} and is redrawn at each interval. Hence,
trajectories cannot be predicted exactly.

\section{Simulator}
\label{SIMULATOR}

The simulator brings together the mission model and the scenario. Under a given
controller, it computes the trajectories of the probe and nodes to
the ground, the mesh network they form there, and the distribution of
captured importance. In what follows, the probe has mass $m$, position
$\vec{p} = (p_x, p_y, p_z)$ and velocity $\vec{v}$, and node $i$ has position
$\vec{p}^{\,i} = (p^i_x, p^i_y, p^i_z)$. Time $t$ is continuous. The controller
decides at instants $t_k = k\,\Delta t_c$ ($k = 0, 1, \dots$), and
subscript $k$ denotes evaluation at $t_k$.

\begin{table*}[tb]
\caption{Mission, scenario, and simulator parameters (slashes: training /
evaluation; triplets: minimum, nominal, maximum envelope curves).}
\label{TABPARAMS}
\centering\footnotesize\setlength{\tabcolsep}{2.0pt}\renewcommand{\arraystretch}{0.88}
\begin{tabular}[t]{l l c l}
\toprule
{Param.} & {Description} & {Value} & {Unit} \\
\midrule
\multicolumn{4}{l}{\textit{Probe (Sections~\ref{PROBEHW} and~\ref{PROBEDYNAMICS})}} \\ \addlinespace[0.5ex]
$m_0$ & Initial mass & 900 & \si{\kg} \\
{--} & Body diameter & 2.8 & \si{\meter} \\
{--} & Loaded dispenser volume & 1.0 & \si{\m^3} \\
$C_D A$ & Drag area ($C_D$ 1.0) & 6.0 & \si{\m^2} \\
$(L/D)_{\max}$ & Authority, fraction of drag & 0.40 & {--} \\
$\tau_c$ & Inner-loop time constant & 5 & \si{\s} \\
$z_0$ & Initial altitude & 15\,000 & \si{\meter} \\
$\Delta t_c$ & Control interval & 20 & \si{\s} \\
\addlinespace
\multicolumn{4}{l}{\textit{Nodes, gateways and release (Sections~\ref{NODEHW}--\ref{EJECTION})}} \\ \addlinespace[0.5ex]
$N$, $M$ & Nodes, gateways on board & 150, 10 & {--} \\
$m_n$, $m_g$ & Node, gateway mass & 1, 5 & \si{\kg} \\
$m/(C_D A)$ & Ballistic coeff., node, gateway & 1\,030, 1\,760 & \si{\kg/\m^2} \\
$N_r$ & Nodes per release interval & 5 & {--} \\
$\sigma_v$ & Ejection speed scale (Rayleigh) & 5 & \si{\m/\s} \\
$p_f$, $p_{f,g}$ & Failure prob., node, gateway & 0.15, 0.05 & {--} \\
$R_s$ & Radius represented by a node & 100 & \si{\meter} \\
$R_c$, $R_g$ & Comm.\ radius, node, gateway & 200, 500 & \si{\meter} \\
\addlinespace
\multicolumn{4}{l}{\textit{Terrain and importance (Section~\ref{MAPGENERATION})}} \\ \addlinespace[0.5ex]
$L_x \times L_y$ & Terrain extent & $12.3 \times 11.5$ & \si{\km} \\
{--} & Cell size & 16 & \si{\meter} \\
{--} & Elevation range (Cassini) & $[-1\,764, 820]$ & \si{\meter} \\
{--} & Stamped basins/plateaus & 5 & {--} \\
{--} & Lake levels (terrain below each) & 5, 10, \ldots, 40 & \% \\
{--} & Candidate basins filled, per level & 0.1 & {--} \\
{--} & Minimum lake area & 0.25 & \si{\km^2} \\
$d_0$ & Shore scale & 500 & \si{\meter} \\
{--} & Dry basin depth, minimum & 10 & \si{\meter} \\
{--} & Residual importance floor & \num{1e-6} & {--} \\
{--} & Terrains (train / test) & 28\,138 / 3\,093 & {--} \\
\bottomrule
\end{tabular}\hfill
\begin{tabular}[t]{l l c l}
\toprule
{Param.} & {Description} & {Value} & {Unit} \\
\midrule
\multicolumn{4}{l}{\textit{Wind (Section~\ref{WINDMODEL})}} \\ \addlinespace[0.5ex]
\multicolumn{4}{l}{Envelope \cite{Lorenz2012PSS}: $>65^\circ$N, $L_s$ 150--170$^\circ$} \\
{--} & Asymptotic speed & $-3$, 22, 50 & \si{\m/\s} \\
{--} & Center altitude of the curves & 0, 35, 38 & \si{\km} \\
{--} & Scale of the curves & 1, 8, 11 & \si{\km} \\
{--} & Meridional bound ($z$ in km) & $1 + 3\,(z/300)^{1/2}$ & \si{\m/\s} \\
{--} & Correlation length of the profiles & 4\,000 & \si{\meter} \\
{--} & Boundary layer top & 2\,000 & \si{\meter} \\
{--} & Vertical grid step & 5 & \si{\meter} \\
$\sigma_b$ & Bias, std.\ dev. & 1.0 & \si{\m/\s} \\
{--} & Bias correlation length & 1\,500 & \si{\meter} \\
$\sigma_n$ & Turbulence, rms \cite{Lorenz2017Icarus} & 0.2 & \si{\m/\s} \\
{--} & Turbulence correlation length & 400 & \si{\meter} \\
\addlinespace
\multicolumn{4}{l}{\textit{Titan and simulation (Sections~\ref{PROBEDYNAMICS}--\ref{MONTECARLO})}} \\ \addlinespace[0.5ex]
$g$ & Surface gravity \cite{Fulchignoni2005Nature} & 1.352 & \si{\m/\s^2} \\
$\rho_0$ & Density at $z$~=~$0$ \cite{Lorenz2012PSS} & 5.3 & \si{\kg/\m^3} \\
$H$ & Atmospheric scale height & 20\,000 & \si{\meter} \\
$\Delta t$, $\Delta t_n$ & Integration step, probe, node & 1, 0.5 & \si{\s} \\
$v_z(0)$ & Initial vertical speed (terminal) & $-12.7$ & \si{\m/\s} \\
{--} & Monte Carlo draws & 50 / 100 & {--} \\
$\beta$ & Reliability level (quantile $1-\beta$) & 0.90 & {--} \\
\bottomrule
\end{tabular}
\end{table*}

\subsection{Probe dynamics and control}
\label{PROBEDYNAMICS}

Two loops steer the probe. The \emph{guidance}, the controller of
Section~\ref{RLCONTROL}, decides once per control interval $\Delta t_c$ the
direction in which the gridfins push the probe and whether to release nodes. An
\emph{inner loop} turns that command into a lateral force on the probe, limited
to the authority $(L/D)_{\max}$ of Section~\ref{PROBEHW}. The probe is a point
mass that starts at $m_0$ and drops by the mass of the nodes and gateways it
releases.

\begin{figure}[tb]
  \centering
  \includegraphics[width=\linewidth]{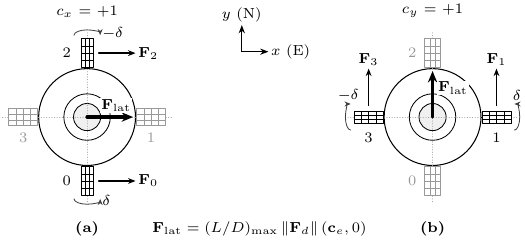}
  \caption{Top view of gridfin actuation for $\vec{F}_{\mathrm{lat}}$
  (Eq.~\eqref{EQCONTROLLAW}). Deflecting opposite fins by $+\delta$ and $-\delta$
  aligns their lift without net torque: (a) fins 0, 2 for $c_x = +1$ ($+x$);
  (b) fins 1, 3 for $c_y = +1$ ($+y$).}
  \label{FIGPROBEMODEL}
\end{figure}

With weight, drag, and lateral control, probe motion obeys
\begin{equation}
m\,\dot{\vec{v}} = m\vec{g} + \vec{F}_d + \vec{F}_{\mathrm{lat}}, \qquad
\dot{\vec{p}} = \vec{v},
\label{EQNEWTONSECONDLAW}
\end{equation}
where $\vec{g} = (0, 0, -g)$. The drag uses the velocity of the probe relative to the air,
$\vec{v}_{\mathrm{rel}} = \vec{v} - \vec{u}(p_z)$, where $\vec{u}(p_z)$ and
$\rho(p_z)$ are the wind and the density of Section~\ref{WINDMODEL} evaluated at
the altitude $p_z$ of the probe. With the dynamic pressure $q =
\tfrac{1}{2}\rho(p_z)\|\vec{v}_{\mathrm{rel}}\|^2$,
\begin{equation}
\vec{F}_d = -q\, C_D A\, \frac{\vec{v}_{\mathrm{rel}}}{\|\vec{v}_{\mathrm{rel}}\|} .
\label{EQDRAGFORCE}
\end{equation}
The control law is
\begin{equation}
\begin{aligned}
\vec{F}_{\mathrm{lat}} &= (L/D)_{\max}\, \|\vec{F}_d\|\, (\vec{c}_e, 0), \\
\tau_c\, \dot{\vec{c}}_e &= \frac{\vec{c}}{\max(1, \|\vec{c}\|)} - \vec{c}_e ,
\end{aligned}
\label{EQCONTROLLAW}
\end{equation}
where $\vec{c} = (c_x, c_y) \in [-1, 1]^2$ is the lateral command (fraction of
$(L/D)_{\max}$ along east $x$ and north $y$, saturated to unit norm) and
$\vec{c}_e$ is the executed fraction. Each guidance action $\Delta\vec{c}$ adds
$\pm 1/3$ to $c_x$ or to $c_y$, clamped to $[-1, 1]$, and the command persists
until another action changes it (Fig.~\ref{FIGPROBEMODEL}).\label{CONTROLACTIONS}

The lag $\tau_c$ stands for the inner loop, which we assume absorbs gusts and
the aerodynamics of the fins, so the probe has no attitude dynamics and $C_D$
includes the fins. At full command, the lateral force balances the horizontal
component of the drag, so the probe moves sideways at
$(L/D)_{\max}/\sqrt{1-(L/D)_{\max}^2} \approx 0.44$ times its fall speed. From
$z_0$, a maximum command held along one axis therefore moves the probe about
6.5~km in still air, more than the 6~km from the center of the map to its edge,
and the winds of Section~\ref{WINDMODEL} add or take a few kilometers. Leaving
the map is thus possible and is left to the agent to avoid.

The simulator integrates Eqs.~\eqref{EQNEWTONSECONDLAW} and~\eqref{EQCONTROLLAW}
with a semi-implicit Euler scheme and a fixed step $\Delta t$. Each run of the
simulator is one descent over one scenario. By convention, the probe starts
at $t_0$ over the center of the map, at the altitude $z_0$ and with
no command, falling at the terminal speed of that altitude, about 13~m/s
(Table~\ref{TABPARAMS}), which it reaches a few seconds after the parachute is
jettisoned, and moving horizontally with the wind of the profile $\vec{u}_s$.
The descent ends at $t_K$,
the end of the control interval in which the probe reaches the terrain, leaves
the map or releases the last of its nodes and gateways.

\begin{figure}[tb]
  \centering
  \includegraphics[width=\columnwidth]{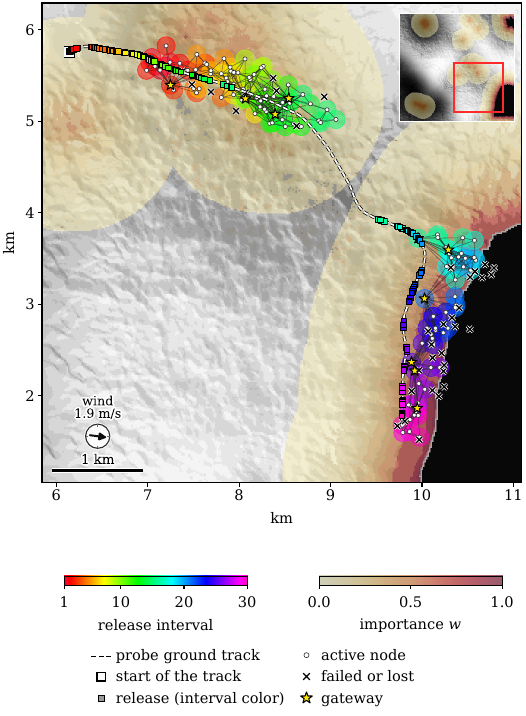}
  \caption{Example FWM deployment along a lake shore ($5.2$~km window in the
  inset), with 30 releases from $z_0 = 15$~km down to $1.8$~km above the
  terrain. Release squares along the probe track (dashed) and active coverage
  disks ($R_s$) are colored by release interval under the true wind
  (column-averaged wind above the scale bar).}
  \label{FIGDEPLOYMENT1}
\end{figure}

\subsection{Node release and descent}
\label{SENSORDISTRIBUTION}
In a control interval with release, the dispenser of Section~\ref{EJECTION}
fires $N_r$ nodes at instants drawn uniformly over the interval $\Delta t_c$,
and the gateway, when ordered, at its middle, $\Delta t_c/2$ after its start.
Each node or gateway leaves with the position and velocity that the probe has
at that instant, plus a horizontal ejection velocity $\vec{v}_e^{\,i}$:
\begin{equation}
\begin{gathered}
\vec{p}^{\,i} = \vec{p}, \qquad
\dot{\vec{p}}^{\,i} = \vec{v} + \vec{v}_e^{\,i} , \\
\vec{v}_e^{\,i} = v_e \, (\cos\varphi,\ \sin\varphi,\ 0) ,
\end{gathered}
\label{EQRELEASESTATE}
\end{equation}
where each node independently draws $\varphi \sim \mathcal{U}(0, 2\pi)$ and
$v_e \sim \mathrm{Rayleigh}(\sigma_v)$ (equivalent to independent
$\mathcal{N}(0, \sigma_v^2)$ horizontal components).

A node then falls as a liftless point mass:
\begin{equation}
m_n \ddot{\vec{p}}^{\,i} = m_n \vec{g} - \tfrac{1}{2}\rho(p^i_z)\,
(C_D A)_n\, \|\vec{v}^{\,i}_{\mathrm{rel}}\|\, \vec{v}^{\,i}_{\mathrm{rel}} ,
\label{EQNODEDESCENT}
\end{equation}
with $\vec{v}^{\,i}_{\mathrm{rel}} = \dot{\vec{p}}^{\,i} - \vec{u}(p^i_z)$,
$(C_D A)_n$ the node drag area (Table~\ref{TABPARAMS}), and
$p^i_z$ the altitude of the node, as for the probe in
Eq.~\eqref{EQDRAGFORCE}, integrated with its own fixed step $\Delta t_n$,
until it lands or leaves the map. A
gateway falls in the same way, with its own mass $m_g$ and a drag area that
scales as $(m_g/m_n)^{2/3}$, as for a node scaled up at the same density.

After
ejection, the drag brings the horizontal velocity of the nodes to that of the
wind in a time of about $v_\infty/g$, with $v_\infty$ their terminal speed, and
in that time the nodes of one release spread apart by some $\sigma_v
v_\infty/g$. This spread grows with the release altitude, because $v_\infty$ is
larger in the thinner air aloft, so ejected nodes take longer to align with the
wind. It
goes from about 85~m for a release 0.5~km above the terrain to about 125~m at
$z_0 = 15$~km (about 150~m when integrated numerically through the full fall). Once that initial velocity is damped, the wind moves
the nodes together and does not spread them further, since all the nodes cross
similar winds. The release parameter $\sigma_v$ is selected to obtain widths of the order of
$R_s$ for typical release altitudes.

Figure~\ref{FIGDEPLOYMENT1} illustrates these effects along an example descent.
Consecutive releases lay nodes along the probe track, bending when the probe
turns, while both batch spread and wind drift grow with release altitude: the
earliest releases (red) are wider and land about 1~km from their release
points, whereas the last ones (magenta) are tighter and drift only about
0.2~km. Depending on the wind profile, releases at 15~km reach drifts of up to
1.4~km in Section~\ref{EXPERIMENTS}. Balancing these altitude, drift, and
spread trade-offs between network formation and effective coverage is what the
agents of Section~\ref{RLCONTROL} must learn.

\subsection{Network coverage}
\label{NETWORKFORMATION}
\label{MONTECARLO}

Let $\mathcal{C}$ denote the map cells within $R_s$ of at least one active
element (node or gateway). Those cells capture a fraction
\begin{equation}
I = \frac{\sum_{(x,y) \in \mathcal{C}} w(x,y)}{\sum_{(x,y)} w(x,y)}
\label{EQCAPTURED}
\end{equation}
of the whole importance of the map. Because $I$ depends on the random wind,
ejection, and failure draws, it is a random variable. As discussed in
Section~\ref{REQUIREMENTS}, the aim is to obtain an acceptable network coverage
even under adverse circumstances. Formally, this requires maximizing a low
quantile of $I$, the \emph{guaranteed importance} $G$~=~$Q_{1-\beta}(I)$
(henceforth the \emph{score}). We set $\beta = 0.9$, so $G$ is the importance fraction
reached or exceeded in 90\% of realizations.

The simulator estimates $G$ via Monte Carlo sampling using 50 random deployment
draws during training (100 during evaluation) for the same terrain, sonde
profile $\vec{u}_s$, and release sequence. Because the probe does not know the
true wind bias $\vec{b}$, each Monte Carlo draw samples its own bias profile at
the start of the episode and applies that same bias to every release. By
contrast, turbulence, ejection velocities, and landing failures are sampled
independently at each release. These sampled biases apply only to the falling
elements, whereas the probe always flies under the true wind. Once all elements
reach the ground, connectivity (Section~\ref{NETOPERATION}) and cell coverage
yield one value of $I$ per draw, and $G$ is their empirical
$(1-\beta)$-quantile. Section~\ref{RESULTSREFERENCE} also reports $I$ under the
true wind of each test episode and evaluates how often $I \ge G$ holds.

\section{Reinforcement learning control system}
\label{RLCONTROL}

Steering the probe and releasing its payload form a sequential decision problem
under uncertainty. This section states that problem (Section~\ref{RLPROBLEM})
and then describes the controllers compared. Section~\ref{DREAMERV3} introduces
DreamerV3 \cite{hafner2023dreamerv3}, a general world-model agent learned from
observations. Section~\ref{FWM} presents our footprint world model (FWM), which
learns only probe motion and release drift while computing the network directly,
and Section~\ref{REFERENCECONTROLLERS} details the hand-designed reference
controllers.

\subsection{Decision problem}
\label{RLPROBLEM}

One episode is one descent of the probe from $t_0$ to $t_K$. At each instant
$t_k$, the agent receives an observation $\vec{o}_k$ and selects an action
$a_k$. The simulator then integrates the next control interval and returns a
reward $r_{k+1}$ and the next observation $\vec{o}_{k+1}$. The wind bias
$\vec{b}$, the turbulence $\vec{n}$, the actuator state $\vec{c}_e$, and the
actual landing points and failures of released nodes are not observed, so the
problem is a partially observable Markov decision process.

\paragraph{Observation}
The observation $\vec{o}_k$ comprises:
\begin{equation}
\vec{o}_k = \bigl(h, \vec{p}_k, \vec{v}_k, \vec{c}_k, N_k, M_k, \vec{u}_s, \sigma_n, w_k, \bar{\mathcal{C}}^{+}_k, G^{+}_k\bigr),
\label{EQOBSERVATION}
\end{equation}
where $h$ is the static terrain elevation, $\vec{p}_k$ and
$\vec{v}_k$ are the probe position and velocity, $\vec{c}_k = (c_x,
c_y)$ is the lateral command at $t_k$, $N_k$ and $M_k$ are the remaining nodes
and gateways, $\vec{u}_s$ is the wind profile, and $\sigma_n$ its turbulence
rms. Nodes send no
telemetry to the probe, which therefore tracks the
deployment in open loop via Section~\ref{MONTECARLO},
propagating at each step only newly released elements from
$(\vec{p}_k, \vec{v}_k)$ across random wind, ejection, and failure
draws. Let $\mathcal{C}_k$ be the random set of covered cells at $t_k$, and
$\bar{\mathcal{C}}_k$ its \emph{coverage map} (per-cell coverage probability in
$[0,1]$):
\begin{itemize}
\item \emph{Residual importance}, $w_k = w\,(1 - \bar{\mathcal{C}}_k)$,
weighting each cell by its uncovered probability and floored at $10^{-6}$ on
land so that $w_k = 0$ occurs only on liquid, so $\vec{o}_k$ needs no liquid
mask.
\item \emph{Projected coverage}, $\bar{\mathcal{C}}^{+}_k$, the coverage map of
$\mathcal{C}^{+}_k$ if a gateway is released in this interval from $(\vec{p}_k, \vec{v}_k)$.
Unlinked nodes add nothing to $\mathcal{C}_k$ until a gateway connects them, and
this virtual gateway makes them visible in $\vec{o}_k$.
\item \emph{Projected score}, $G^{+}_k$, the score $G$ of $\mathcal{C}^{+}_k$.
\end{itemize}

\begin{figure*}[tb]
  \centering
  \includegraphics[width=\textwidth]{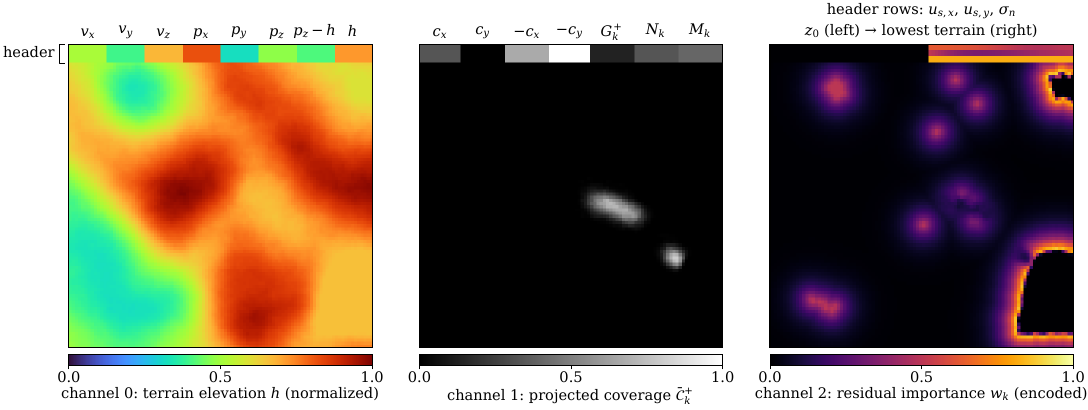}
  \caption{Observation $\vec{o}_k$ at one step of the descent in
  Fig.~\ref{FIGDEPLOYMENT1}, packed into a $96 \times 96 \times 3$ array in
  $[0, 1]$. Each channel places a $96 \times 90$ map ($128$~m cells) below a
  six-row scalar header: Channel~0 holds terrain elevation $h$ under probe
  velocity, position, height above ground, and local terrain elevation;
  Channel~1 holds projected coverage $\bar{\mathcal{C}}^{+}_k$ under lateral
  commands, $G^{+}_k$, and remaining payload $(N_k, M_k)$; Channel~2 holds
  residual importance $w_k$ (land mapped onto $[1/255, 1]$, liquid at $0$)
  under $\vec{u}_s$ and $\sigma_n$ (zeroed above the probe).}
  \label{FIGOBSERVATION}
\end{figure*}

All controllers operate on inputs derived from the three maps downsampled from
the $16$~m simulator grid to $96 \times 90$ cells of $128 \times 128$~m each. To provide a single,
self-contained interface compatible with the visual encoder of DreamerV3, the
simulator packs $\vec{o}_k$ into a $96 \times 96 \times 3$ array in $[0, 1]$,
placing the three maps below a six-row header that encodes the scalars,
$\vec{u}_s$, and the turbulence rms $\sigma_n$ (Fig.~\ref{FIGOBSERVATION}).

\paragraph{Actions}
Each $t_k$ pairs \emph{guidance} and \emph{release} commands:
\begin{equation}
\begin{aligned}
a_k &= (\Delta\vec{c}_k,\ a^{r}_k) \in \mathcal{A} = \mathcal{G} \times \mathcal{R}, \\
\mathcal{G} &= \bigl\{(0,0),\ (\pm\tfrac{1}{3}, 0),\ (0, \pm\tfrac{1}{3})\bigr\}, \\
\mathcal{R} &= \bigl\{\varnothing,\ \texttt{NODES},\ \texttt{NODES+GATEWAY}\bigr\},
\end{aligned}
\label{EQACTIONSET}
\end{equation}
where $\vec{c}_{k+1} = \clip(\vec{c}_k + \Delta\vec{c}_k, -1, 1)$
(Sections~\ref{CONTROLACTIONS}--\ref{SENSORDISTRIBUTION}). If nodes or gateways
are exhausted, that component is omitted.

\paragraph{Reward}
The cumulative reward at $t_k$ is the Monte Carlo estimate $G_k$ of the score
for $\mathcal{C}_k$. The reward of each interval is its increment, $r_{k+1} =
G_{k+1} - G_k$, with $G_0 = 0$, so the episode return is
$\sum_{k=0}^{K-1} r_{k+1} = G$.

\paragraph{Policy}
A \emph{policy} is a control law that maps the history $(\vec{o}_{0:k},
a_{0:k-1})$ available at $t_k$ to an action $a_k \in \mathcal{A}$, or to a
probability distribution over $\mathcal{A}$. Solving the problem means finding a policy maximizing the expected final score
$\mathbb{E}[G]$ across scenarios and random draws.

\subsection{World-model agents and DreamerV3}
\label{DREAMERV3}

\begin{figure}[tb]
  \centering
  \includegraphics[width=\columnwidth]{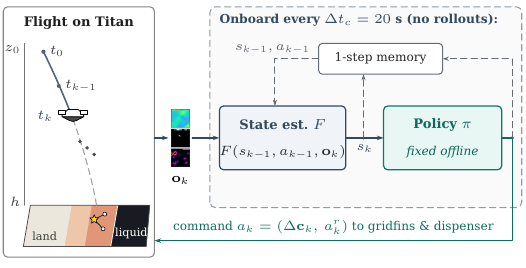}
  \caption{Online flight loop shared by DreamerV3 and FWM
  (Eq.~\eqref{EQONBOARD}). Every $\Delta t_c = 20$~s, the state estimator $F$
  updates $s_k$ from $\vec{o}_k$ and $(s_{k-1}, a_{k-1})$, and the
  offline-trained policy $\pi$ outputs $a_k = (\Delta\vec{c}_k, a_k^r)$
  directly, with no onboard rollouts.}
  \label{FIGONLINE}
\end{figure}

Because $(\vec{o}_{0:k}, a_{0:k-1})$ grows at every step, a world-model agent
summarizes it in a fixed-size internal state $s_k$ and parametrizes the policy
$\pi(\,\cdot \mid s_k)$ as a neural network (the \emph{actor}) giving the
probabilities of the 15 actions in $\mathcal{A}$. In flight, only $F$ and the actor run at each $t_k$, with no onboard rollouts
(Fig.~\ref{FIGONLINE}):
\begin{equation}
\wmblock{
  \wmrow{State estimator:}{s_k}{= F(s_{k-1}, a_{k-1}, \vec{o}_k),} \\
  \wmrow{Policy:}{a_k}{\sim \pi(\,\cdot \mid s_k),}
}
\label{EQONBOARD}
\end{equation}
initialized from $\vec{o}_0$ at $t_0$. During training $a_k$ is sampled from
$\pi$ to explore. In evaluation, DreamerV3 still samples from $\pi$ following
its standard protocol \cite{hafner2023dreamerv3} (greedy action selection is
also reported in Section~\ref{RESULTSDREAMER}), whereas FWM acts greedily.

\begin{figure*}[tb]
  \centering
  \includegraphics[width=\textwidth]{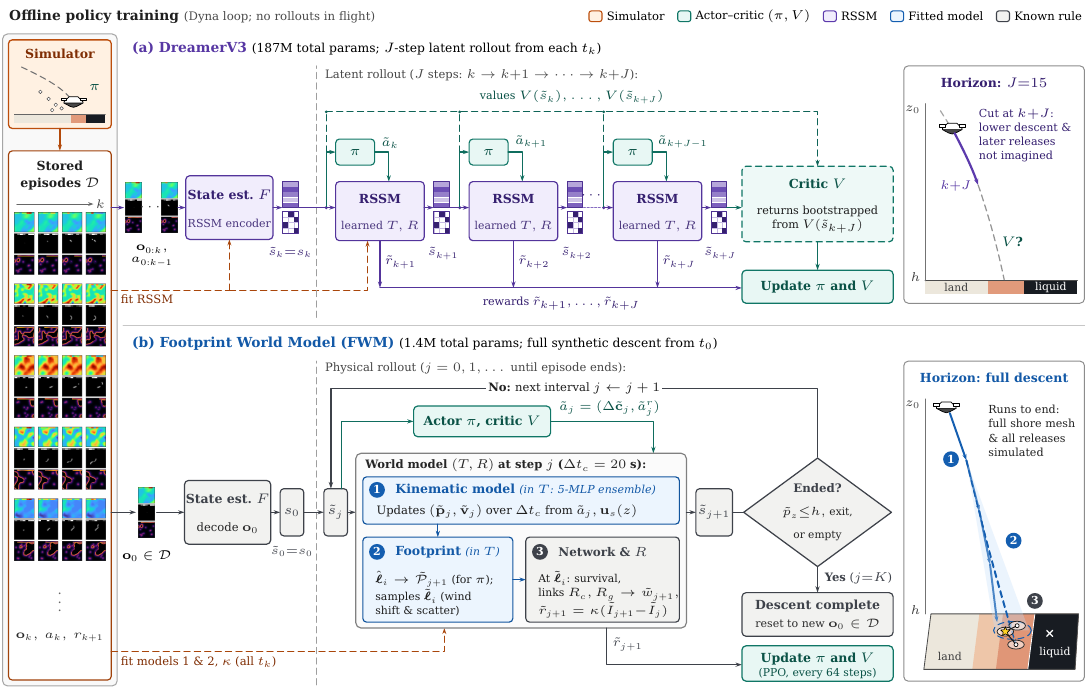}
  \caption{Offline policy training via world-model rollouts. Left:
  simulator descents stored in $\mathcal{D}$ fit the world model and seed
  synthetic rollouts. (a) DreamerV3 encodes a replayed history up to $t_k$ into
  $\tilde{s}_k = s_k$ and rolls out its learned RSSM $(T, R)$ for $J = 15$
  latent steps, bootstrapping remaining returns from $V(\tilde{s}_{k+J})$. (b)
  FWM unpacks an initial $\vec{o}_0 \in \mathcal{D}$ into $\tilde{s}_0 = s_0$
  and iterates its physical world model $(T, R)$ (blocks 1--3) to the end of
  the descent, updating $(\pi, V)$ every 64 steps via PPO.}
  \label{FIGWORLDMODELS}
\end{figure*}

Offline, $\pi$ is trained with a \emph{world model}
comprising a transition model $T$ and a reward model $R$. Simulator episodes
stored in a replay buffer $\mathcal{D}$ both fit the world model and seed
imagined descents (\emph{synthetic rollouts}) starting at
$\tilde{s}_{k_0} = s_{k_0}$ from episodes in $\mathcal{D}$. For
$j = k_0, k_0 + 1, \dots$, a rollout evolves without observations or simulator
calls:
\begin{equation}
\wmblock{
  \wmrow{Policy:}{\tilde{a}_j}{\sim \pi(\,\cdot \mid \tilde{s}_j),} \\
  \wmrow{Transition model:}{\tilde{s}_{j+1}}{\sim T(\,\cdot \mid \tilde{s}_j, \tilde{a}_j),} \\
  \wmrow{Reward model:}{\tilde{r}_{j+1}}{= R(\tilde{s}_j, \tilde{a}_j, \tilde{s}_{j+1}),}
}
\label{EQWORLDMODEL}
\end{equation}
Alongside $\pi$, a \emph{critic} network is also trained to estimate the state-value
function $V(\tilde{s}_j)$, the expected remaining reward from $\tilde{s}_j$ to
the end of the episode. On these synthetic trajectories, policy-gradient
updates adjust $\pi$ directly to raise the probability of actions whose rollout
return exceeds $V(\tilde{s}_j)$, while $V$ itself is used only offline,
never in flight. Periodically, $\pi$ is flown in the simulator to
expand $\mathcal{D}$ and refit the world model, following the Dyna scheme
\cite{Sutton1991Dyna}. DreamerV3 and FWM share both loops and differ in how
$(F, T, R)$ are built (Fig.~\ref{FIGWORLDMODELS}).

DreamerV3 \cite{hafner2023dreamerv3} learns $(F, T, R)$ end to end from the
$96 \times 96 \times 3$ image observations as a Recurrent State-Space Model
(RSSM). Because prediction errors in latent space compound rapidly without new
observations \cite{Janner2019NeurIPS}, DreamerV3 rolls out a short fixed
horizon of $J = 15$ steps ($300$~s, about $3.8$~km of descent) from replayed
states $\tilde{s}_k = s_k$ and relies on bootstrapped critic values
$V(\tilde{s}_{k+J})$ for the rest of the fall (Fig.~\ref{FIGWORLDMODELS}a). We
train the \texttt{size200m} configuration ($187$~million parameters,
Table~\ref{TABRLTRAINING}). Because DreamerV3 requires a discount factor $\gamma < 1$, we set
$\gamma \approx 0.99$, matching its $96$-step discount horizon to the duration
of a descent.

\begin{table*}[tb]
\caption{Parameters of the reference controllers and settings of the two
learned agents.}
\label{TABRLTRAINING}
\centering\footnotesize
\begin{tabular}{l l l}
\toprule
{Symbol} & {Description} & {Value} \\
\midrule
\multicolumn{3}{l}{\textit{Reference controllers (Section~\ref{REFERENCECONTROLLERS})}} \\ \addlinespace[0.5ex]
{--} & Radius of the gain map, guarded greedy and lookahead & 200 m \\
{--} & Release threshold of guarded greedy & 0.05\% of the map importance \\
{--} & Gateway spacing, guarded greedy and lookahead & 400 m \\
{--} & Releases per gateway: guarded greedy, lookahead / aimed shoreline / shoreline & 3 / 4 / 6 \\
{--} & Edge guard: horizon / margin & 6 intervals / 800 m \\
{--} & Overlap limit: guarded greedy / lookahead & 0.6 / 0.35 \\
{--} & Lookahead approach altitude & 4\,500 m \\
{--} & Lookahead threshold fraction / retarget fraction & 0.6 / 0.6 \\
{--} & Command horizon: lookahead / aimed shoreline & 3 / 2 intervals \\
{--} & Target band (shoreline and aimed shoreline): shore / dry-basin fallback & 300--500 m / $w \ge 0.9 \max w$ \\
{--} & Release distance: shoreline / aimed shoreline & 150 m / 300 m \\
{--} & Shoreline release altitude and separation & 5\,000 m, 400 m \\
\addlinespace
\multicolumn{3}{l}{\textit{DreamerV3 (Section~\ref{DREAMERV3})}} \\ \addlinespace[0.5ex]
{--} & Observation input (packed image, Fig.~\ref{FIGOBSERVATION}) & $96 \times 96 \times 3$ \\
{--} & Model size (preset of \cite{hafner2023dreamerv3}) / total parameters & size200m ($\sim$187M) \\
{--} & Parallel environments & 8 \\
{--} & Batch size $\times$ batch length & $8 \times 80$ steps \\
{--} / $J$ & Train ratio / rollout horizon & 64 / 15 steps \\
$\gamma$ & Discount, as the horizon $1/(1-\gamma)$ & 96 steps \\
{--} & Replay capacity / environment steps & \num{1e6} / \num{1.35e7} \\
{--} & Learning rate / return $\lambda$ / actor entropy scale & \num{4e-5} / 0.95 / \num{3e-4} \\
\addlinespace
\multicolumn{3}{l}{\textit{FWM (Section~\ref{FWM})}} \\ \addlinespace[0.5ex]
{--} & Policy input: scene maps / window at predicted landing / scalars & $96 \times 90 \times 5$ / $24 \times 24 \times 2$ / 86 \\
{--} & Actor--critic parameters & $\sim$1.07M \\
{--} & Kinematic ensemble / parameters & 5 networks, $2 \times 256$, SiLU ($\sim$0.36M) \\
{--} & Velocity noise of the kinematic model in offline rollouts & 0.1 m/s \\
{--} & Footprint model: center / dispersion parameters & 8 / 7 \\
{--} & Exploration episodes / Dyna episodes per cycle & 3\,000 / 40 \\
{--} & Synthetic rollouts $\times$ intervals per iteration & $1\,024 \times 64$ \\
{--} & Iterations / Dyna cycle period & 2\,000 / 100 \\
{--} & PPO \cite{Schulman2017PPO}: epochs, minibatch, clip, entropy, learning rate & 4, 4\,096, 0.2, 0.01, \num{3e-4} \\
$\gamma$, $\lambda$ & Discount, GAE $\lambda$ \cite{Schulman2016GAE} & 1, 0.95 \\
$\kappa$ & Rollout reward scale: calibration episodes / final value & 150 held-out / 0.74 \\
\bottomrule
\end{tabular}
\end{table*}

\subsection{The footprint world model}
\label{FWM}

In our descent-and-deployment problem, most of the rules are known beforehand: elements
landing in liquid ($w = 0$) or outside the map are lost, impact failures occur
with probabilities $p_f$ and $p_{f,g}$, active networks form through multihop
links of ranges $R_c$ and $R_g$ to gateways, and each active element covers a
disk of radius $R_s$ (Section~\ref{NETWORKFORMATION}). Only two steps depend on
the unknown winds and on the unobserved actuator state $\vec{c}_e$: how the probe
moves over $\Delta t_c$, and where a released batch lands on the surface. FWM
fits compact models only for those two steps and applies the known deployment
rules directly (Fig.~\ref{FIGWORLDMODELS}b). Keeping the terrain $h$, sonde
profile $\vec{u}_s$, and landed elements in physical coordinates avoids
latent-state drift, so offline rollouts run all the way to the end of the
descent without discounting ($\gamma = 1$). Including its actor--critic network
$(\pi, V)$, FWM has $1.4$~million learned parameters, $130$~times fewer than
DreamerV3 (Table~\ref{TABRLTRAINING}).

\paragraph{Physical state and policy}
Unlike DreamerV3, $F$ forms a physical state from $\vec{o}_k$ and past
releases:
\begin{equation}
s_k = \bigl(\vec{p}_k,\ \vec{v}_k,\ \vec{c}_k,\ N_k,\ M_k,\
\mathcal{P}_k,\ w_k\bigr),
\label{EQFWMSTATE}
\end{equation}
paired with the static terrain $h$ and wind profile $\vec{u}_s$, where
$\mathcal{P}_k$ lists the nominal landing centers predicted for all elements
released up to $t_k$. A convolutional actor--critic maps $s_k$ to action
probabilities $\pi(\,\cdot \mid s_k)$ and value $V(s_k)$.

\paragraph{World model}
One simulated step implements $(T, R)$, advancing $\tilde{s}_j$ under action
$\tilde{a}_j = (\Delta\tilde{\vec{c}}_j,\ \tilde{a}_j^r)$ to $\tilde{s}_{j+1}$
and $\tilde{r}_{j+1}$ through three blocks (Fig.~\ref{FIGWORLDMODELS}b): the
first two form the transition model $T$ and the third the reward model $R$.

First, the \emph{kinematic model} updates $(\tilde{\vec{p}}_j, \tilde{\vec{v}}_j)$ over $\Delta t_c$:
\begin{equation}
(\tilde{\vec{p}}_{j+1},\ \tilde{\vec{v}}_{j+1}) = (\tilde{\vec{p}}_j,\ \tilde{\vec{v}}_j)
+ g_\theta(\tilde{s}_j, \tilde{a}_j),
\label{EQKINEMATIC}
\end{equation}
where $g_\theta$ is an ensemble of five small multilayer perceptrons driven by
the probe state, updated lateral command, payload mass, and local sonde wind.

Second, upon release, the \emph{footprint model} maps each
element $i$ from its release altitude $z_r$ and horizontal state
$\vec{p}_{r,xy}, \vec{v}_{r,xy} \in \mathbb{R}^2$ directly to a
nominal landing center $\hat{\boldsymbol{\ell}}_i \in \mathbb{R}^2$ (stored in
$\mathcal{P}_k$ in flight and in $\tilde{\mathcal{P}}_{j+1}$ during rollouts),
without integrating Eq.~\eqref{EQNODEDESCENT} step by step:
\begin{equation}
\begin{split}
\hat{\boldsymbol{\ell}}_i = {}& \vec{p}_{r,xy} + \boldsymbol{\alpha}_v \odot \vec{v}_{r,xy}
+ \boldsymbol{\alpha}_0 \\
& + \boldsymbol{\alpha}_u \odot \int_{h(\hat{\boldsymbol{\ell}}_i)}^{z_r} \vec{u}_{s,xy}(z')\,
e^{-z'/(2 \hat H)}\, dz' ,
\end{split}
\label{EQFOOTPRINT}
\end{equation}
where $\odot$ denotes element-wise multiplication. Under the terminal-speed
approximation $v_\infty(z') \propto e^{z'/(2\hat H)}$, integrating in altitude
rather than time turns horizontal drift under $\vec{u}_{s,xy} = (u_{s,x},
u_{s,y})$ down to $h(\hat{\boldsymbol{\ell}}_i)$ into a direct sum over the
vertical wind grid (solved iteratively), with fitted parameters $\boldsymbol{\alpha}_v,
\boldsymbol{\alpha}_0, \boldsymbol{\alpha}_u, \hat{H}$ and a gateway drift
factor. During offline rollouts, actual landings
$\tilde{\boldsymbol{\ell}}_i$ are sampled around
$\hat{\boldsymbol{\ell}}_i$ via zero-mean Gaussian episode-wide and
per-element shifts.

Third, \emph{network survival, connectivity, and reward} are evaluated directly
on all sampled landings $\tilde{\boldsymbol{\ell}}_i$ accumulated so far,
discarding elements in liquid ($w = 0$), outside the map, or failing on impact
($p_f, p_{f,g}$) and updating multihop links ($R_c, R_g$) to surviving
gateways. From the resulting single-draw coverage map $\tilde{\mathcal{C}}_{j+1}$
(replacing the Monte Carlo average $\bar{\mathcal{C}}_k$ used in flight), FWM
computes:
\begin{equation}
\tilde{w}_{j+1} = w\,(1 - \tilde{\mathcal{C}}_{j+1}), \qquad
\tilde{r}_{j+1} = \kappa\,(\tilde{I}_{j+1} - \tilde{I}_j),
\label{EQIMAGINEDREWARD}
\end{equation}
where $\tilde{I}_j = \sum_{(x,y)} w(x,y)\,\tilde{\mathcal{C}}_j(x,y) \big/
\sum_{(x,y)} w(x,y)$ and $\kappa$ scales single-draw returns
$\tilde{I}$ to the $10\%$-quantile score $G$.

\begin{algorithm}[tb]
\caption{Offline Dyna training of FWM.}
\label{ALGFWM}
\footnotesize
\begin{algorithmic}[1]
\State $\mathcal{D} \gets$ 3\,000 map-blind random-waypoint simulator episodes
\State Fit the kinematic and footprint models on $\mathcal{D}$ and calibrate $\kappa$
\For{iteration $= 1, \dots, 2\,000$}
  \State Advance 1\,024 rollouts 64 steps with $\pi$ (reset ended ones)
  \State Update $\pi$ and $V$ with PPO on the rollout rewards $\tilde{r}_{j+1}$
  \If{iteration is a multiple of 100}
    \State Fly 40 simulator episodes with $\pi$ and add them to $\mathcal{D}$
    \State Refit both models on $\mathcal{D}$ and recalibrate $\kappa$
  \EndIf
\EndFor
\end{algorithmic}
\end{algorithm}

\begin{figure*}[tb]
  \centering
  \includegraphics[width=\textwidth]{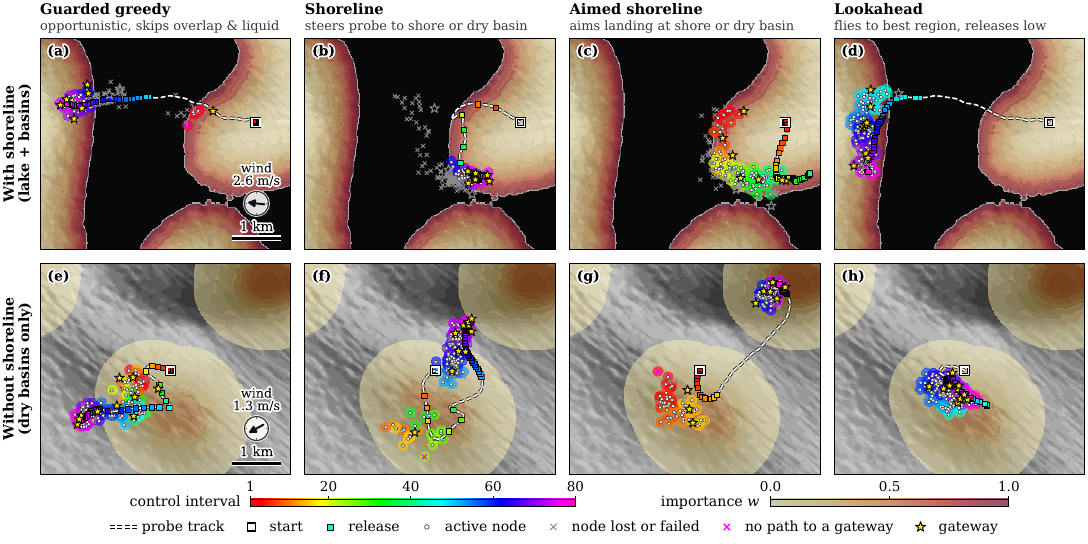}
  \caption{Reference controllers on a lake-shore terrain (a--d) and a lake-free
  terrain (e--h), each under a shared wind realization (column-averaged wind
  above each scale bar). Release squares along the probe track and active
  coverage disks ($R_s$) are colored by control interval.}
  \label{FIGCONTROLLERS}
\end{figure*}

\paragraph{FWM Dyna training} Algorithm~\ref{ALGFWM} summarizes offline training,
starting from random weights $(\pi, V)$. In the map-blind exploration episodes,
the probe steers toward random coordinates and releases at random altitudes.
Each fit uses the simulator descents in $\mathcal{D}$: the kinematic model
learns from consecutive probe states, the footprint model from the
projected-coverage maps and landing residuals, and $\kappa$ from $150$ held-out
episode scores $G$. The PPO updates \cite{Schulman2017PPO} use Generalized Advantage
Estimation \cite{Schulman2016GAE}. In total, FWM flies $3\,800$ simulator
descents ($282\,000$ training steps, under $0.25\%$ of the synthetic rollout
steps).

\subsection{Reference controllers}
\label{REFERENCECONTROLLERS}

We compare the learned agents with four hand-designed controllers
(Fig.~\ref{FIGCONTROLLERS}). All use the same information as the agents (probe
state, wind profile $\vec{u}_s$, and maps), and their constants were tuned via
a grid sweep on 30 maps disjoint from the test terrains
(Table~\ref{TABRLTRAINING}).
\begin{itemize}
\item \emph{Guarded greedy} does not steer toward any target (it only corrects
its course to stay inside the map). At each interval, it uses $\vec{u}_s$ to
predict where a batch released immediately would land and releases when there
is sufficient residual importance around that point, limited overlap with
existing coverage, and no element is predicted to land in liquid. It also
releases whenever the remaining intervals are just enough for the pending
batches.
\item \emph{Shoreline} flies the probe toward the nearest point on the shore
band ($300$--$500$~m inland from the liquid) and releases when the probe is
within $150$~m of that point or below $5$~km above the terrain. It then moves
along the shore band, keeping release points at least $400$~m apart. It ignores wind
drift during descent. On terrains without lakes, it targets the dry-basin
floors instead.
\item \emph{Aimed shoreline} uses the same targets but steers the predicted
landing point of the nodes onto them rather than the probe itself, thus
compensating for wind drift.
\item \emph{Lookahead} first flies, without releasing, toward the reachable
region where releases are predicted to capture the most residual importance.
Below $4.5$~km above the terrain, it releases whenever the predicted gain
exceeds an adaptive threshold, overlap is low, and no element is predicted to
land in liquid. It also forces releases at higher altitudes, without the liquid
check, once the remaining intervals just suffice for the pending batches.
\end{itemize}
Every controller releases each gateway together with a node batch
(\texttt{NODES+GATEWAY}, Eq.~\eqref{EQACTIONSET}): with its first batch and
then every 6 batches (\emph{shoreline}), 4 (\emph{aimed shoreline}), or 3
(\emph{guarded greedy} and \emph{lookahead}). The latter two also release a
gateway early when the predicted landing point lies more than $400$~m
from all previous gateways, or when the number of remaining gateways
equals the number of remaining batches. Any gateways still on board after the
last batch are released in the following intervals.
\section{Experimental results}
\label{EXPERIMENTS}

\begin{table*}[tb]
\caption{Test performance across the $3\,093$ unseen terrains: guaranteed score
$G$, true-wind captured importance $I$, reliability fraction ($I \ge G$), and
FWM's relative gain in mean and worst-tenth $G$ ($95\%$ paired-bootstrap
confidence intervals) and percentage of terrains won.}
\label{TABRESULTSABS}
\centering\footnotesize
\begin{tabular}{l S[table-format=1.2] S[table-format=1.2] S[table-format=1.2] S[table-format=1.2] S[table-format=2.0] l l S[table-format=3.0]}
\toprule
& \multicolumn{3}{c}{Test $G$ (\%)} & \multicolumn{2}{c}{True-wind $I$} & \multicolumn{3}{c}{FWM relative gain in $G$} \\
\cmidrule(lr){2-4} \cmidrule(lr){5-6} \cmidrule(lr){7-9}
{Controller} & {Mean} & {Median} & {Worst tenth} & {Mean (\%)} & {$I \ge G$ (\%)} & {Mean (\%)} & {Worst tenth (\%)} & {Won (\%)} \\
\midrule
Guarded greedy & 0.71 & 0.36 & {$\approx 0$} & 0.83 & 77 & $+617$ [583, 656] & {$> 10^3$} & 100 \\
Shoreline & 2.97 & 2.44 & 0.67 & 3.52 & 89 & $+71.0$ [68.4, 73.6] & $+176.5$ [155.3, 201.1] & 97 \\
Aimed shoreline & 3.89 & 3.17 & 1.08 & 4.54 & 88 & $+30.4$ [28.8, 31.9] & $+71.7$ [60.6, 84.5] & 90 \\
Lookahead & 3.74 & 3.15 & 1.26 & 4.13 & 87 & $+35.9$ [34.6, 37.1] & $+46.5$ [41.0, 52.0] & 93 \\
DreamerV3 & 3.53 & 2.87 & 1.14 & 4.16 & 88 & $+43.6$ [42.2, 45.2] & $+61.6$ [53.3, 70.8] & 94 \\
FWM & 5.08 & 4.41 & 1.85 & 5.80 & 87 & {--} & {--} & {--} \\
\bottomrule
\end{tabular}

\vspace{0.35em}
\begin{minipage}{\textwidth}\scriptsize
\emph{Note:} Scores are single-digit because even without overlap the sensors
cover only a small fraction of the scene, aside from failures, scatter, and wind.
\end{minipage}
\end{table*}

\begin{figure}[tb]
  \centering
  \includegraphics[width=\columnwidth]{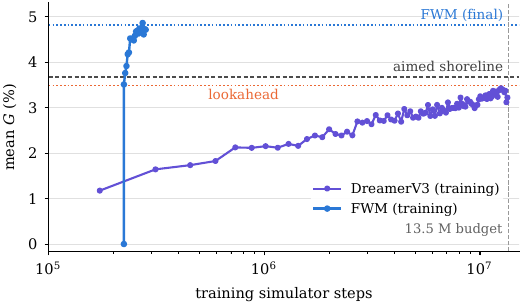}
  \caption{Training sample efficiency on the 100 tracking terrains: mean score
  $G$ versus training simulator steps for FWM and DreamerV3. Horizontal lines
  mark final scores for FWM and the top reference controllers on the same
  terrains.}
  \label{FIGLEARNING}
\end{figure}

All controllers are evaluated on the unseen test terrains of the $10\%$ holdout
set ($3\,093$ maps). Every controller flies each test terrain once under a
shared wind realization, so the comparison is paired terrain by terrain. Each
episode is scored by its guaranteed importance $G$ (Section~\ref{MONTECARLO})
and by its captured importance $I$ under the true wind drawn for that episode, both
reported in percent. When comparing two controllers in terms of $G$, we report
three metrics: the relative percentage gain in the overall mean, the relative
gain in the worst-tenth mean (the average over the $10\%$ of terrains where
each controller scores lowest), and the percentage of terrains on which one
strictly outperforms the other. Whereas $G$ guards against wind and failure
uncertainty within a single terrain, the worst-tenth mean measures robustness
across the most unfavorable terrains. For the two relative gains, $95\%$
confidence intervals are obtained by paired bootstrap resampling of the test
terrains.
Figure~\ref{FIGLEARNING} tracks training progress on a separate set of 100
manually selected terrains, disjoint from both training and test sets, against
the simulator steps (simulated control intervals) consumed for training.

\subsection{Overall controller comparison}
\label{RESULTSREFERENCE}

Table~\ref{TABRESULTSABS} summarizes test performance across the $3\,093$
terrains. Among the reference controllers, steering is essential: without it,
\emph{guarded greedy} reaches only $G = 0.71\%$, whereas steering toward
high-value bands quadruples the score (\emph{shoreline}), and compensating for
wind drift (\emph{aimed shoreline}) or flying to the best reachable region
(\emph{lookahead}) raises mean $G$ to $3.74\%$--$3.89\%$. The two top rules
trade strengths: they tie on terrains with lakes ($3.18\%$ vs.\ $3.17\%$),
\emph{aimed shoreline} leads on the quarter of lake-free terrains ($6.05\%$ vs.\
$5.46\%$) by visiting multiple dry basins from higher altitude, and
\emph{lookahead} achieves the strongest worst-tenth score among the reference
rules ($1.26\%$ vs.\ $1.08\%$). DreamerV3 improves on \emph{shoreline}
($3.53\%$), yet still trails both \emph{aimed shoreline} and \emph{lookahead} in
mean $G$.

FWM outperforms every baseline across all metrics (mean $G = 5.08\%$, with
$4.32\%$ on terrains with lakes and $7.37\%$ on lake-free terrains). Relative to
the strongest reference controller on each metric, it gains $30\%$ in the mean
and $47\%$ in the worst tenth (winning on $90\%$--$93\%$ of terrains), and it
surpasses DreamerV3 by $44\%$ in the mean and $62\%$ in the worst tenth (winning
on $94\%$). Under the true wind, captured importance $I$ equals or exceeds $G$
on $87\%$--$89\%$ of terrains for all five steered controllers, close to the
$90\%$ target ($\beta = 0.90$), with FWM also attaining the highest true-wind
coverage ($I = 5.80\%$).

\begin{figure*}[tbp]
  \centering
  \includegraphics[width=\textwidth]{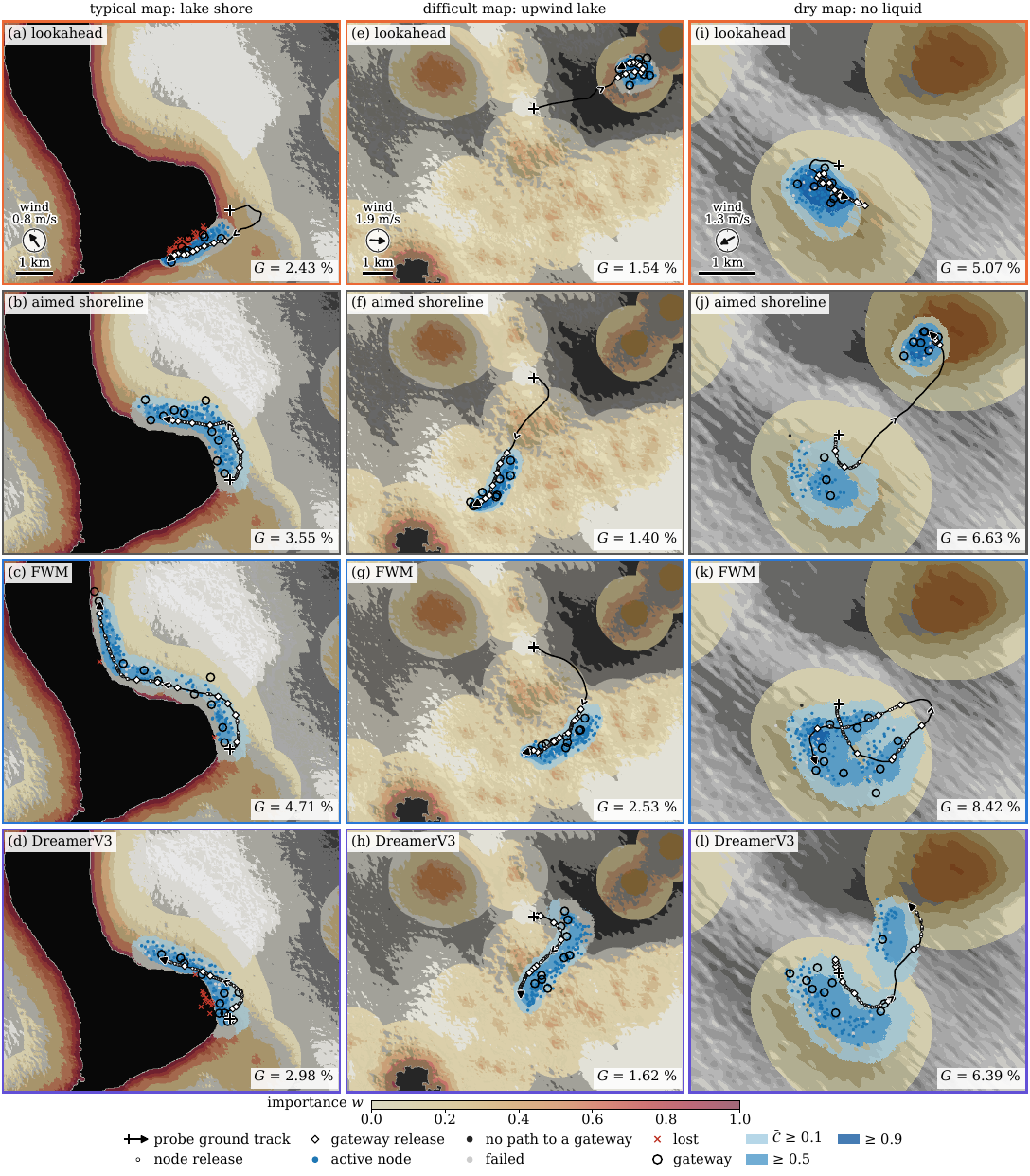}
  \caption{Comparison of \emph{lookahead}, \emph{aimed shoreline}, FWM, and
  DreamerV3 on three test terrains, each under a shared wind (column-averaged
  wind above each scale bar): a lake shore (left), an upwind lake unreachable
  against the wind (center), and a lake-free terrain (right). Panels show tracks,
  true-wind landings, coverage probability $\bar{\mathcal{C}}$, and score $G$.}
  \label{FIGCASES}
\end{figure*}

\begin{figure*}[tbp]
  \centering
  \includegraphics[width=\textwidth]{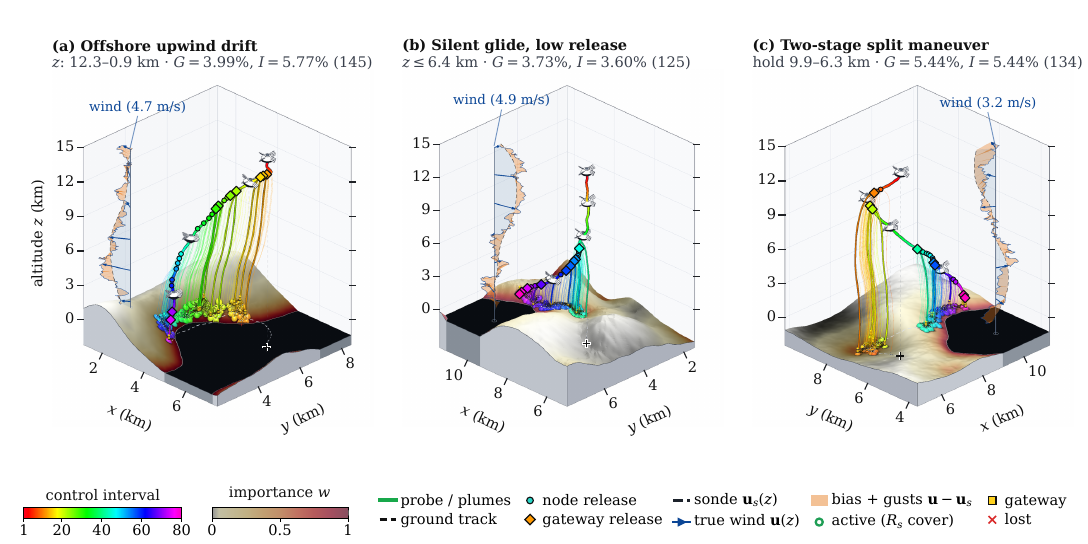}
  \caption{Three 3D descents of FWM from $z_0 = 15$~km on unseen test terrains
  ($6.4 \times 6.4$~km windows): (a) banking over a bay to drift releases onto
  a shore, (b) gliding across bare highlands before releasing low along an
  inlet, and (c) splitting releases between an upland basin and a distant
  shore. Tracks, falling plumes, and $R_s$ ground footprints are colored by
  control interval; vertical columns compare $\vec{u}_s(z)$ with true wind
  $\vec{u}(z)$, and panel headers report $G$, $I$, and active elements (out of
  160).}
  \label{FIGDESCENT3D}
\end{figure*}

Figure~\ref{FIGCASES} illustrates the behavioral differences between controllers
on three test terrains. On the lake shore (left), \emph{lookahead} crowds late drops onto a
short stretch after forced early releases fall into the bay, whereas
\emph{aimed shoreline} covers a wider arc from higher altitude and FWM paces
its releases down to $2$~km to form a continuous coastal chain
(Fig.~\ref{FIGCASES}a--c). When the only lake lies far upwind (center),
\emph{aimed shoreline} fights the headwind and runs out of altitude over bare
ground (explaining its weaker worst-tenth score), \emph{lookahead} settles for
a small downwind basin, and FWM abandons the unreachable lake to link two
larger basins downwind (Fig.~\ref{FIGCASES}e--g). On the lake-free terrain
(right), FWM loops over the central basin down to low altitude, outperforming
both \emph{aimed shoreline}'s high two-basin pass and \emph{lookahead}'s single
pass (Fig.~\ref{FIGCASES}i--k). Across all three maps, DreamerV3 steers toward
high-value regions but empties its dispenser early (above $3.6$~km), leaving
lower-altitude segments uncovered (Fig.~\ref{FIGCASES}d, h, l).

Figure~\ref{FIGDESCENT3D} shows in 3D how FWM coordinates lateral banking against
wind shear with release timing on three further terrains: banking over a bay to
drift releases onto a shore (Fig.~\ref{FIGDESCENT3D}a), gliding across bare
highlands down to a low inlet (Fig.~\ref{FIGDESCENT3D}b), or splitting its
payload between an upland basin and a distant shore across a 20-interval pause
(Fig.~\ref{FIGDESCENT3D}c).

\subsection{World-model and component analysis}
\label{RESULTSDREAMER}

The training curves (Fig.~\ref{FIGLEARNING}) show that FWM outperforms
DreamerV3 using under one-thirtieth of its simulator budget ($0.28$~million vs.\
$13.5$~million steps), training in $29.5$~h on a single NVIDIA L4 GPU versus
about $680$~h ($28$~days) for DreamerV3. After initial map-blind exploration
($0.22$~million steps), FWM rises almost vertically through offline PPO updates
inside the learned model, whereas DreamerV3 improves slowly and levels off below
both top reference rules. Switching DreamerV3 to greedy action selection at test
time leaves mean $G$ unchanged ($3.52\%$ vs.\ $3.53\%$), ruling out policy
sampling noise.

In flight, a full descent spans about $80$--$85$ control intervals (and requires
at least $30$ intervals for releases). Whereas FWM and \emph{lookahead} pace releases nearly to
touchdown (averaging $75$ and $80$ intervals), DreamerV3 empties its dispenser
roughly two-thirds of the way down (interval $55$ on average, still
$\sim 5$~km aloft), leaving no payload for lower altitudes where wind
dispersion shrinks. This early depletion reflects its short rollout horizon
($J = 15$) and $96$-step discount, in contrast to FWM's undiscounted
full-descent rollouts ($\gamma = 1$).

Onboard cost is dominated by the shared
$100$-draw Monte Carlo update of $\vec{o}_k$ after each release ($\approx 1$~s
on one Intel Core i7-13700K CPU core), while evaluating $(F, \pi)$ takes a
median of $9$~ms for FWM versus $131$~ms for DreamerV3, completing in a small
fraction of each $\Delta t_c = 20$~s control interval.

Controlled variants of FWM isolate what drives this gap. Replacing only the
analytical network-coverage block (Eq.~\eqref{EQIMAGINEDREWARD}) with a neural
reward predictor cuts mean $G$ by $34\%$ and worst-tenth $G$ by $54\%$,
dropping FWM into DreamerV3's score range despite keeping unpacked physical
inputs and undiscounted full-descent rollouts. Inferring multihop connectivity
and coverage from a scalar reward signal, rather than the packed image format,
is therefore the main bottleneck explaining why DreamerV3 levels off.
Conversely, replacing the closed-form drift integral (Eq.~\eqref{EQFOOTPRINT})
with a learned multilayer perceptron while retaining the deployment rules
leaves test performance unchanged. FWM's advantage thus stems from modeling
landings in surface coordinates and scoring the ground network analytically,
not from a closed-form drift law.

\section{Conclusions and future work}
\label{CONCLUSION}

This study shows that DRL can yield practical, real-time policies for coupled
guidance and aerial IoT network deployment during descent to Titan,
outperforming hand-crafted rules across thousands of unseen test terrains. More
broadly, our results point to a general principle for world-model control in
missions governed by known physical or operational laws: forcing an end-to-end
model to infer complex, structured objectives from observations and scalar
rewards is its primary bottleneck. Learning only the uncertain dynamics in
explicit physical coordinates while evaluating known mission criteria
analytically avoids latent drift, enables full-horizon rollouts, and achieves
stronger guaranteed performance at a fraction of the computational cost.

Natural extensions toward flight-grade mission studies include refining the
environment with progressive descent imaging, 6-DoF probe and release
dynamics, spatially varying coastal winds, and terrain-dependent radio
propagation, alongside multi-seed comparisons against model-free baselines.
Where higher onboard compute is available, short-horizon lookahead search inside
FWM can further improve action selection during flight without altering the
trained policy \cite{BertsekasCastanon1999}. Beyond Titan, this
physics-informed world-model architecture could transfer naturally to aerial sensor-network deployment on other
atmosphere-bearing bodies such as Mars or Venus.

\section*{CRediT authorship contribution statement}
\noindent\textbf{Francisco J. Parrado-Garc\'ia:} Conceptualization, Methodology, Software, Investigation, Data curation, Visualization, Writing -- Review \& Editing.

\noindent\textbf{Javier Vales-Alonso:} Conceptualization, Methodology, Software, Investigation, Formal analysis, Writing -- Original Draft, Writing -- Review \& Editing, Supervision.

\section*{Declaration of competing interest}
The authors declare no competing financial interests or personal relationships
that could have appeared to influence this work.

\section*{Acknowledgments}
We thank EuroHPC JU for access to MareNostrum~5 (BSC, Spain) and MeluXina
(LuxProvide, Luxembourg).

\section*{Funding}
Supported by Google Cloud education credits and EuroHPC JU project
EHPC-DEV-2026D12-295.

\section*{Data availability}
Code and test maps will be released upon publication.

\section*{Declaration of generative AI and AI-assisted technologies in the
writing process} During manuscript preparation, the authors used Claude
(Anthropic) and Gemini (Google) to assist in editing text and preparing
figures/tables from their own data, and reviewed and edited the content as
needed, taking full responsibility for the published article.

\setlength{\bibsep}{2.2pt plus 0.5pt}
\bibliographystyle{elsarticle-num}
\bibliography{references,titan}

\end{document}